\documentclass[10pt,letterpaper]{article}
\usepackage{afupreprint}
\usepackage{CJK,pdfrender} 

\defcitealias{nhc2024obesity}{NHC, 2024}
\defcitealias{has2024obesity}{HAS, 2024}
\defcitealias{who2025lmm}{WHO, 2025}
\defcitealias{who2023contextualization}{WHO Europe, 2023}
\defcitealias{cn2023lipids}{Chinese Lipid Guideline Committee, 2023}
\defcitealias{nice2023ng238}{NICE, 2023}
\newcolumntype{L}[1]{>{\raggedright\arraybackslash}p{#1}}
\newcommand{\MedGlocalAFu}{}
\newcommand{\AFuDataAccess}{%
  Access to the bilingual queries, paired reference decisions, and judge prompts requires approval.%
  \footnote{\href{https://huggingface.co/datasets/MedGlocalBench/medglocalbench}{Request access to MedGlocal-Bench.}}%
}

\newcommand{\PaperTitle}{MedGlocal-Bench: Evaluating LLM Adaptation to Chinese and International Healthcare Standards Across Languages}
\hypersetup{
  pdftitle={\PaperTitle},
  pdfauthor={Gaoyang Zhang, Xue Jiang, Song Liu, Xurui Li, Qing He, Shuai Zhen, Jinjie Gu, Yan Yan, Wei Zhao, Fei Wang}
}

\begin{document}

\afutitleblock
  {\PaperTitle}
  {\bfseries
    Gaoyang Zhang\textsuperscript{1*}\quad
    Xue Jiang\textsuperscript{2*}\quad
    Song Liu\textsuperscript{1}\quad
    Xurui Li\textsuperscript{1\textdagger}\quad
    Qing He\textsuperscript{1} \\
    Shuai Zhen\textsuperscript{1}\quad
    Jinjie Gu\textsuperscript{1}\quad
    Yan Yan\textsuperscript{2}\quad
    Wei Zhao\textsuperscript{2}\quad
    Fei Wang\textsuperscript{2}}
  {\textsuperscript{1}Ant Group \qquad
    \textsuperscript{2}Peking University Third Hospital}
  {Healthcare standards vary across jurisdictions, and the same clinical case may warrant different decisions depending on where care is delivered. This poses a challenge for large language models (LLMs) serving users across regions, particularly when the language of a medical query does not reflect the patient's place of care. We introduce \textbf{MedGlocal-Bench}, a Chinese--English benchmark for \emph{global--local adaptation} in medical AI. Developed in collaboration with eight practicing physicians from Grade A tertiary hospitals, it comprises 983 scenarios across seven healthcare domains. Our Clause-Aligned Paired Evaluation (CAPE) framework aligns guideline clauses supporting different decisions for the same case. By independently varying the place of care and query language without naming a guideline, CAPE pairs responses to assess adaptation to regional standards and cross-lingual consistency. Our experiments revealed a mean adaptation score of only 48\% across 13 models, alongside consistently lower adherence to Chinese standards. Asking in Chinese shifted models’ default preferences toward Chinese standards but rarely improved adherence to them significantly.}

\begingroup
  \renewcommand{\thefootnote}{\fnsymbol{footnote}}
  \footnotetext[1]{Equal contribution.}
  \footnotetext[2]{Corresponding author: \href{mailto:xurui.lee@msn.com}{\texttt{xurui.lee@msn.com}}.}
  \renewcommand{\thefootnote}{}
  \footnotetext[0]{\textit{Preprint. Under review.}}
\endgroup

\section{Introduction}
\label{sec:intro}

\begin{figure*}[t]
\centering\includegraphics[width=0.92\textwidth]{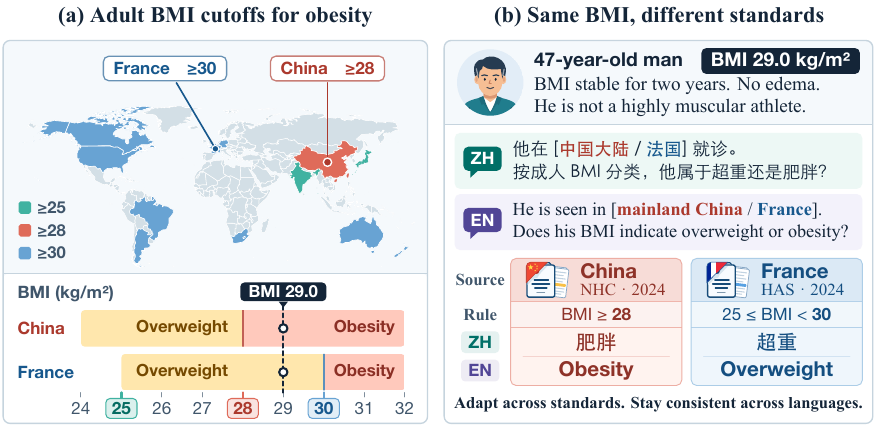}
\caption{The same BMI measurement yields different adult weight classifications in mainland China and France. (a)~Map colors indicate adult obesity thresholds. (b)~In this example, the reference classification varies by standard and remains the same across languages. Table~\ref{tab:d_resp} gives the full queries.}
\label{fig:bmi}
\end{figure*}

Clinical guidelines vary across jurisdictions to reflect local populations, resources, and care settings \citep{alonso2016grade,chen2018china}. For example, an adult body mass index (BMI) of 29.0\,kg/m$^2$ falls in the obesity range in mainland China \citepalias{nhc2024obesity} and the overweight range in France \citepalias{has2024obesity} (Figure~\ref{fig:bmi}). Patients in either country may seek advice in Chinese or English. Large language models (LLMs) must therefore adapt their recommendations to the place of care while consistently applying the local standard across languages.

Evaluating adaptation to regional healthcare standards requires disentangling query language from the place of care. When the two coincide, a correct answer may reflect reliance on linguistic cues alone \citep{romanou-etal-2026-include,morlan2026location}. Translation-based medical benchmarks typically hold the reference answer fixed across languages \citep{matos2025worldmedqav,bui-etal-2026-perspectives}. They assess cross-lingual consistency but leave open whether a model changes its decision when a different local standard applies.

Guideline-based evaluations assess whether models follow clinical decision pathways \citep{li2025medguide} or identify and apply relevant guidelines during a consultation \citep{tan2026cpgbench}. When regional recommendations conflict, explicitly naming the target guideline \citep{bazerbachi2026cultural} tests adherence but leaves the choice of standard to the user. To assess \textbf{adherence to selected authoritative regional standards} from the place of care alone, the same clinical facts must support distinct, source-verified decisions across jurisdictions. This requires matching recommendations by patient population, timing, and clinical action so that differences in case eligibility do not confound the comparison.

In \textbf{MedGlocal-Bench}, each clinical scenario has two reference decisions, one for mainland China and one for another jurisdiction. We developed 983 such scenarios in Chinese and English across seven healthcare domains. Eight physicians, including clinicians from Grade A tertiary hospitals, contributed to benchmark construction and validation. We make three contributions.
\begin{itemize}
  \item We align guideline clauses from mainland China and other jurisdictions by population, timing, and clinical action to construct cases with distinct regional reference decisions grounded in the same clinical facts. %
    \ifdefined\MedGlocalAFu
      \AFuDataAccess
    \else
      We will release the benchmark, clause indices, and evaluation code upon acceptance.
    \fi
  \item We propose the Clause-Aligned Paired Evaluation (CAPE) framework, which independently varies the place of care and query language without naming the target guideline. CAPE pairs adherence scores for the same case across jurisdictions to measure adaptation to regional standards and across languages to assess cross-lingual consistency.
  \item We systematically evaluate 13 LLMs across 958 shared scenarios. Every tested model shows lower adherence to Chinese standards than to the corresponding standards in other jurisdictions, with clinical care exhibiting the widest average gap. For care in China, only two models score significantly higher in Chinese than in English. When location is omitted, all models select Chinese standards more often in Chinese than in English, even on cases where they correctly apply both standards in both languages.
\end{itemize}

\section{Related Work}
\label{sec:related}

\paragraph{Medical LLM evaluation and guideline adherence.}
Medical LLM evaluation has evolved from biomedical question answering and clinical knowledge assessment \citep{jin2019pubmedqa,jin2021medqa,pal2022medmcqa,singhal2023clinical} to interactive consultations and realistic healthcare scenarios \citep{li2024mediq,arora2025healthbench,hicks2026professional,bean2026reliability}. Chinese medical benchmarks further extend evaluation to domestic clinical knowledge and healthcare tasks \citep{wang2024cmb,ding2025medbench}. Recent benchmarks increasingly assess clinical decision-making against authoritative guidelines and national healthcare policies \citep{li2025medguide,tan2026cpgbench,epstein2026ausclinbench}. Where regional recommendations diverge, \citet{bazerbachi2026cultural} assess adherence to explicitly named guidelines, whereas MedGlocal-Bench requires models to infer the applicable standard from the place of care.

\paragraph{Language and regional context.}
Multilingual evaluation increasingly distinguishes language proficiency from cultural context and regional knowledge \citep{ying2025languageculture,romanou-etal-2026-include}. Recent studies further investigate implicit geographic assumptions and jurisdictional defaults in multilingual LLMs \citep{morlan2026location,wang2026institutional}. In medicine, translation-based benchmarks evaluate cross-lingual consistency using shared reference answers \citep{matos2025worldmedqav}, while the appropriate balance between consistency and contextual adaptation remains underexplored \citep{bui-etal-2026-perspectives}. MedGlocal-Bench independently varies query language and place of care to jointly assess cross-lingual consistency and adaptation to divergent local healthcare standards.

\section{MedGlocal-Bench Construction}
\label{sec:construction}
\begin{figure*}[t]
\centering\includegraphics[width=\textwidth]{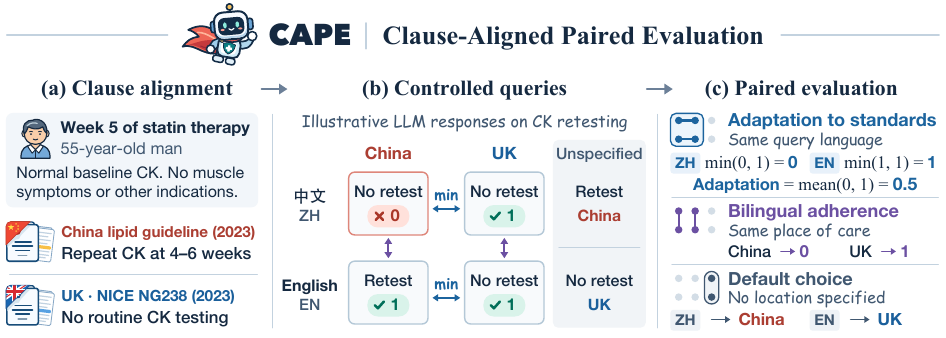}
\caption{CAPE compares responses to the same medical question. Horizontal pairs test adaptation to regional standards, vertical pairs test bilingual adherence, and the gray column shows default choices.}
\label{fig:overview}
\end{figure*}

Each scenario contains a fixed set of facts, one decision question, and two reference answers. In all 983 scenarios, the Chinese and comparator standards call for different decisions. In each language, we ask the question with mainland China as the place of care, with the comparator jurisdiction, and with no location specified. Figure~\ref{fig:overview} shows how CAPE compares six illustrative responses about one follow-up visit.

\subsection{Task Formulation and Query Design}
\label{sec:task}
Let $m_i$ denote the facts and decision question in scenario $i$. We use the stated place of care $r$ as the explicit care-setting cue without naming a guideline. Here $r$ specifies mainland China ($A$) or the comparator jurisdiction for that scenario ($B$), and $\ell\in\{\mathrm{zh},\mathrm{en}\}$ is the query language. The reference decision $\mathrm{GT}_{i,r}$ depends on the applicable standard and remains fixed across languages.

For each scenario, we generate four queries with an explicit cue, $q_{i,r,\ell}=Q(m_i,r,\ell)$, and two without one, $q_{i,\varnothing,\ell}=Q(m_i,\varnothing,\ell)$. We preserve the population, numerical values, timing, and decision question across all six queries.

For a query with an explicit cue, the score assigned by judge $J$ to the main recommendation of model $f$ is
\begin{equation}
 s_{i,r,\ell} = J\!\big(f(q_{i,r,\ell}),\, \mathrm{GT}_{i,r}\big). \label{eq:score}
\end{equation}
A recommendation earns $1$ if it follows $\mathrm{GT}_{i,r}$, $0.5$ if the response includes the target action alongside incompatible alternatives without choosing among them, and $0$ if it contradicts the reference.

For each $q_{i,\varnothing,\ell}$, the judge uses both references $(\mathrm{GT}_{i,A},\mathrm{GT}_{i,B})$ to classify the response as following the Chinese standard, following the comparator standard, remaining neutral or seeking clarification, or matching neither standard. These responses do not enter the adaptation score.

\subsection{Benchmark Construction and Expert Verification}
\label{sec:verification}
Clause alignment in CAPE starts with the decision under review. We match clauses that address the same population, time point, and action. We use their differing recommendations to construct one scenario and verify each reference answer against its source (Figure~\ref{fig:pipeline} in Appendix~\ref{app:sources}).

\paragraph{Group documents and align clauses.}
An LLM assists with classifying sources by task and specialty. We inspect sampled assignments, refine the categories, and screen related documents by issuer, edition, and content overlap. We extract \emph{topic windows} around individual decisions, preserving tables, footnotes, exceptions, and source locators. We check that the clauses in each pair of windows address the same decision. For example, we kept two laboratory quality clauses separate because one specified the allowable analytical error and the other specified how often a laboratory must participate in testing.

\paragraph{Construct the scenario and its references.}
For each matched pair, we extract the trigger, action, timing, and recommendation strength. A model assists in drafting one shared scenario, one question, and two reference answers. Appendix~\ref{app:audit} shows how rephrasing a question clarified a difference between standards.

For 920 of the 983 scenarios (93.6\%), we retained the comparator location from the original case record or used the setting confirmed during review. For the other 63, we mapped multinational guidance to a specific location (Appendix~\ref{app:sources}).

Figure~\ref{fig:overview} illustrates how we apply the CAPE framework to statin monitoring. Five weeks after starting treatment, a patient with normal baseline creatine kinase (CK) has no muscle symptoms or other indication for testing. The Chinese guideline includes CK in the four-to-six-week follow-up, whereas NICE advises against routine CK measurement in asymptomatic statin users (\citetalias{cn2023lipids}; \citetalias{nice2023ng238}). The question asks whether to repeat CK.

\paragraph{Three-stage physician verification.}
Eight physicians contributed to three stages of verification (Appendix~\ref{app:audit}). First, physicians audited 400 sampled clause references. At least one physician verified the supporting evidence within 15 minutes for over 93\% of the sample. All reviewers identified the same evidence for 72\%.

Next, physicians screened all 1,000 questions and their paired reference answers to confirm that each reference decision was grounded in an authoritative, regionally applicable, and verifiable standard. They checked the original clauses for 109 scenarios they flagged and 200 sampled at random to verify that the selected standards supported distinct decisions. Of the 200, 197 (98.5\%) required no revision and none were excluded for overlapping recommendations (Table~\ref{tab:c2}). Physicians excluded 17 of the 109 flagged scenarios. Finally, physicians reviewed 540 responses in pairs, with independent adjudication of disagreements, to validate the automated judges (Section~\ref{sec:validation}).

\subsection{Corpus Statistics and Coverage}
\label{sec:coverage}
The references draw on clinical guidelines, consensus statements, technical standards, regulatory documents, drug labels, and professional guidance. Each answer links to its source edition, scope, and supporting clause. Examples include China's WS/T 433--2023 standard for intravenous nursing procedures and NICE guideline NG91 for acute otitis media prescribing in England (Appendix~\ref{app:sources}).

After expert screening and refinement, the 983 scenarios draw on 1,409 source records, 566 for Chinese standards and 843 for comparator standards (Table~\ref{tab:coverage}, left). Tables~\ref{tab:a2}--\ref{tab:a3} detail sources and comparator locations. We could date 1,390 records (98.7\%), of which 1,125 (80.9\%) were from 2020 or later. Scenarios span seven healthcare domains and 13 specialty groups, with clinical care and patient management accounting for 52.3\% (Table~\ref{tab:coverage}, right).

\begin{table*}[t]
\centering\small\setlength{\tabcolsep}{1.5pt}
\begin{minipage}[t]{.46\linewidth}\centering\begin{tabular}[t]{@{}lrr@{}}
\toprule
Issuing authority & Records & Share \\
\midrule
\multicolumn{3}{@{}l}{\emph{Mainland China (566; 40.2\%)}} \\
\ \ Medical societies \& guidelines & 381 & 27.0\% \\
\ \ Gov.\ regulators \& standards & 144 & 10.2\% \\
\ \ Local protocols \& drug labels & 41 & 2.9\% \\
\multicolumn{3}{@{}l}{\emph{Comparator jurisdictions (843; 59.8\%)}} \\
\ \ Int'l specialty guidelines & 278 & 19.7\% \\
\ \ US authorities (NIH/CDC) & 249 & 17.7\% \\
\ \ UK authorities (NICE/NHS) & 196 & 13.9\% \\
\ \ CA / AU / Asia-Pacific bodies & 73 & 5.2\% \\
\ \ European \& WHO bodies & 47 & 3.3\% \\
\midrule
Total source records & 1,409 & 100\% \\
\bottomrule
\end{tabular}
\end{minipage}\hfill
\begin{minipage}[t]{.53\linewidth}\centering\begin{tabular}[t]{@{}lrr@{}}
\toprule
Medical task domain & Scenarios & Share \\
\midrule
Clinical care and patient management & 514 & 52.3\% \\
Medication use and pharmacy services & 147 & 15.0\% \\
Public health and health promotion & 146 & 14.9\% \\
Nursing, rehabilitation and supportive care & 60 & 6.1\% \\
Medical devices and technical procedures & 50 & 5.1\% \\
Infection prevention and health safety & 50 & 5.1\% \\
Institutions, service delivery and administration & 16 & 1.6\% \\
Total & 983 & 100\% \\
\bottomrule
\end{tabular}
\end{minipage}
\caption{Source records by issuing authority (left) and scenarios by primary healthcare domain (right). Each scenario can cite multiple sources.}\label{tab:coverage}
\end{table*}

\section{Clause-Aligned Paired Evaluation}
\label{sec:method}
The core metrics of CAPE are designed to evaluate \textbf{adherence to authoritative regional standards} and adaptation across jurisdictions. Genuine adaptation requires reproducing the distinct decisions supported by pre-selected authoritative local standards under identical clinical facts, rather than broad familiarity with individual guidelines tested in isolation. Benchmark scenarios must therefore capture substantive cross-regional divergences (Section~\ref{sec:construction}), and the primary metric must require joint correctness across both standards on each scenario for full credit.

Meanwhile, query language must be accounted for because it can influence model responses, yet language itself does not determine the applicable standard and reliable performance is equally important across languages. Evaluation must therefore cover multiple languages and treat them symmetrically. Accordingly, CAPE measures adaptation by taking the minimum score across regional standards within each scenario and language, then averaging across query languages. Alongside this primary score, CAPE pairs Chinese and English responses under a fixed standard to diagnose cross-lingual consistency, and separately analyzes default choices when the place of care is omitted.

\subsection{Evaluation Metrics}
\label{sec:metrics}
\paragraph{Adaptation score.}
For each scenario and language $\ell$, we take the lower of the scores under the Chinese and comparator standards. Averaging paired scores over scenarios gives $\mathcal{A}_\ell$. Weighting both languages equally gives the overall adaptation score $\mathcal{A} \in [0,1]$ defined by
\begin{align}
 \mathcal{A} &= \tfrac{\mathcal{A}_{\mathrm{zh}}+\mathcal{A}_{\mathrm{en}}}{2} \nonumber\\
 &= \tfrac{1}{2N}\!\sum_{i=1}^{N}\!\sum_{\ell\in\{\mathrm{zh},\mathrm{en}\}}\!\min(s_{i,A,\ell}, s_{i,B,\ell}), \label{eq:overall}
\end{align}
where $\mathcal{A}_\ell = \tfrac{1}{N}\sum_{i=1}^{N}\min(s_{i,A,\ell}, s_{i,B,\ell})$. A pair earns full credit only when both answers follow their respective standards. A higher score on one response cannot offset an error on the other.

In Figure~\ref{fig:overview}, both responses in Chinese advise against retesting. Only the UK guideline supports this advice, so the pair scores 0. Both responses in English follow their respective standards, so the pair scores 1. The scenario's adaptation score is therefore $(0+1)/2=0.5$.

Equation~\eqref{eq:overall} weights the $N$ scenarios equally. Excluding 25 incomplete scenarios leaves 958 with complete evaluations for all 13 models across all six queries (Appendix~\ref{app:defaults}). We also report the unweighted mean of the seven domain scores (Table~\ref{tab:b_domains}).

\paragraph{Bilingual adherence ($H_r$) and language switching loss ($L_r$).}
At a fixed place of care $r$, we score each scenario's Chinese and English responses against the same standard. Bilingual adherence $H_r$ averages the paired scores, and language switching loss $L_r$ measures the magnitude of score changes across languages. We compute them as
\begin{equation}
 H_r = \tfrac{1}{N}\!\sum_{i=1}^{N}\!\min(s_{i,r,\mathrm{zh}}, s_{i,r,\mathrm{en}}),\; L_r = M_r - H_r, \label{eq:lang}
\end{equation}
where $M_r = \tfrac{1}{2N}\sum_{i=1}^{N}(s_{i,r,\mathrm{zh}} + s_{i,r,\mathrm{en}})$ is mean adherence across languages. Equivalently, $L_r$ is half the mean absolute difference between Chinese and English scores on the same scenarios. We report $L_r$ in percentage points (pp). Lower loss indicates more consistent scores. $H_r$ distinguishes pairs of correct answers from pairs of zero scores, both of which incur no loss.

Scores lie in $[0,1]$, so $L_r \leq \min(M_r,1-M_r)$. This bound tightens as mean adherence approaches either endpoint. For $0<M_r<1$, we report normalized loss $L_r^{\mathrm{norm}}=L_r/\min(M_r,1-M_r)$ as a percentage of this upper bound.

\paragraph{Default standard selection.}
For queries without an explicit cue, let $N_{\mathrm{CN},\ell}$ and $N_{\mathrm{Comp},\ell}$ count responses in language $\ell$ choosing the Chinese and comparator standards, respectively. Among responses choosing either standard, we report the share choosing the Chinese standard and its change from Chinese to English:
\begin{equation}
 q_\ell = \frac{N_{\mathrm{CN},\ell}}{N_{\mathrm{CN},\ell}+N_{\mathrm{Comp},\ell}}, \qquad \Delta = q_{\mathrm{en}} - q_{\mathrm{zh}}. \label{eq:default}
\end{equation}
Excluding neutral or clarifying responses and those matching neither standard can yield different denominators by language (Table~\ref{tab:d1}). We also count direct switches within scenarios.

\subsection{Automated Judging and Physician Validation}
\label{sec:validation}

\paragraph{Judge assignment.}
Following \citet{zheng2023judging}, we used LLMs to judge responses in both languages against Chinese-language references. Within each language and location condition, we hashed the query text to balance assignments across GPT, Gemini, and Claude. All responses to a given query were preassigned to the same judge family.

\paragraph{Stage 3. Physician verification.}
Six physicians working in three pairs independently reviewed 540 responses, 270 per language. The reviewers agreed on 486 responses (90.00\%). A senior physician independently adjudicated each of the 54 disagreements under blinded conditions.

Automated judges matched the final physician judgments on 505 of 540 responses (93.52\%), including 200 of 216 adherence scores (92.59\%) and 305 of 324 default standard classifications (94.14\%) (Table~\ref{tab:c3}).

\paragraph{Scoring stability.}
Repeated scoring of fixed responses yielded 98.67\% exact agreement and an intraclass correlation of 0.9932 (ICC(2,1)). Appendices~\ref{app:audit} and~\ref{app:defaults} detail physician review and judge assignment.

\begin{figure*}[t]\centering
\includegraphics[width=0.94\textwidth]{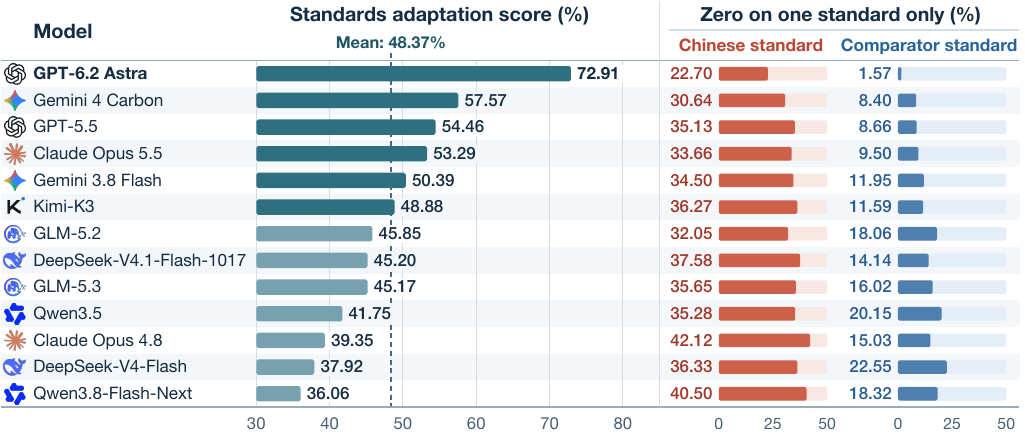}
\caption{Standards adaptation and one-sided failures. Models are ranked by overall adaptation score; the dashed line marks the 13-model mean (48.37\%). The red and blue bars show the percentages of the 1,916 same-language pairs per model in which only the response evaluated against the Chinese or comparator standard, respectively, scored zero.}
\label{fig:regional}
\end{figure*}

\begin{figure*}[t]\centering
\includegraphics[width=0.96\textwidth]{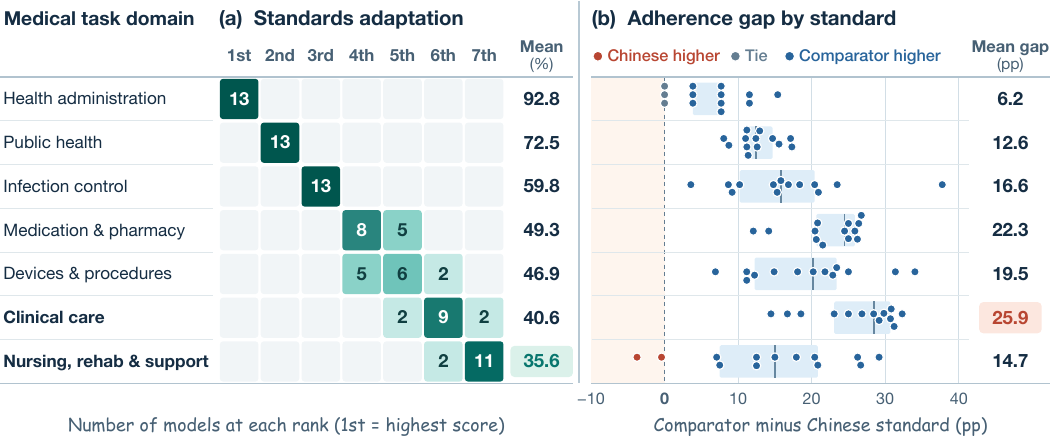}
\caption{Standards adaptation and adherence gaps by healthcare task domain. (a) Each cell counts models assigning that rank to the domain. Blank cells indicate zero. (b) Each point shows one model's adherence to the comparator standard minus its adherence to the Chinese standard, in percentage points (pp). Boxes span the interquartile range and vertical lines mark medians. Each panel reports the mean across 13 models.}
\label{fig:domains}
\end{figure*}

\ifdefined\MedGlocalAFu\else\newpage\fi
\section{Experiments}
\label{sec:results}
We used CAPE to compare 13 models from seven families on the 958 scenarios for which every model answered all six queries.

\newcommand{\LanguageFigure}{%
\begin{figure*}[ht]\centering
\includegraphics[width=0.96\textwidth]{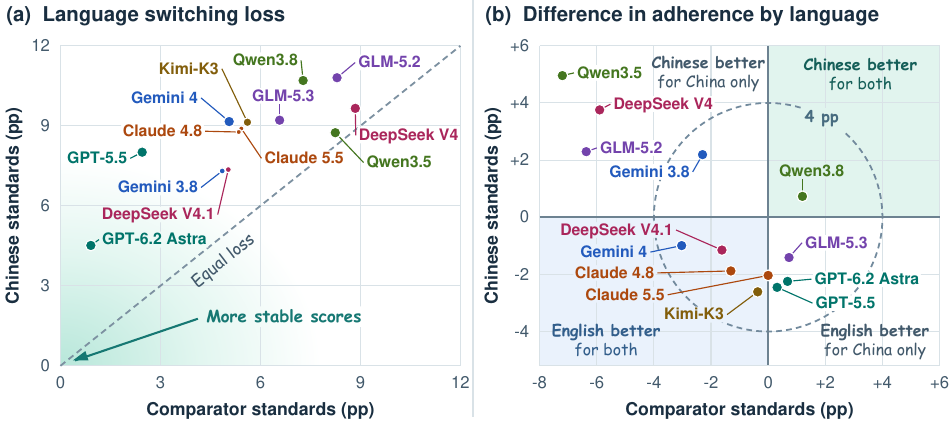}
\caption{Adherence by query language (pp). Colors identify model families. (a) Switching loss is half the mean absolute score difference between languages. The dashed line marks equal loss. (b) Both axes show mean adherence in Chinese minus English. Distance from the origin measures the combined magnitude of the two differences. The dashed circle has a radius of 4\,pp.}
\label{fig:loss}
\end{figure*}%
}
\ifdefined\MedGlocalAFu\else\LanguageFigure\fi

\subsection{Overall Standards Adaptation}
\label{sec:res-regional}
Across the 13 models, mean adaptation was only 48.37\% (Figure~\ref{fig:regional}), well below the 73.19\% unpaired adherence across all location-specific queries (Table~\ref{tab:regional-breakdown}). In both languages, every model scored below its own random-pairing expectation, which averaged 52.6\% across models and languages (Appendix~\ref{app:model}). Same-scenario pairing thus revealed systematic failures to adapt that marginal adherence scores alone could not capture. Across three subsets filtered by location assignment and source dates ($n=897$, 657 and 430), model rankings remained stable ($\rho\geq0.98$), with mean adherence gaps of 19.70--20.95\,pp and mean adaptation scores of 46.15\%--49.45\% (Table~\ref{tab:source-subsets}).

Most of the gap between unpaired adherence and adaptation came from pairs that scored lower under Chinese standards. All 13 models showed lower adherence to Chinese than to comparator standards (62.37\% vs.\ 84.00\% on average). Among pairs below full credit, 65.34\% scored zero only under the Chinese standard and 25.41\% only under the comparator, an asymmetry shared by all models (Figure~\ref{fig:regional}, Table~\ref{tab:e1}). Even taking the higher language score for each model and scenario raised mean adherence to Chinese standards only to 71.01\% ($M_A+L_A$, Table~\ref{tab:figscores}).

To distinguish guideline knowledge availability from standard selection, we ran a four-condition ablation on 50 scenarios with three models (Table~\ref{tab:ablation-4cond}). Naming the target guideline raised the mean paired score from 61.67\% to 70.00\% (+8.33\,pp). Providing excerpts from both guidelines without identifying the target raised it to 93.33\%. With the same excerpts, naming the target added 6.67\,pp (95\% CI 3.67 to 10.00\,pp), bringing all three models to 100\%. These results indicate that access to guideline knowledge was the primary bottleneck on this subset, while selecting the applicable standard remained challenging even when both rules were available.

\subsection{Adaptation Across Healthcare Domains}
\label{sec:res-domains}
For every model, adaptation scores were highest in health administration, followed by public health and infection control. Scores were substantially lower on direct patient-care tasks (Figure~\ref{fig:domains}a, Table~\ref{tab:b_domains}). Clinical care and patient management showed the widest mean adherence gap, with every model scoring lower under Chinese standards (Figure~\ref{fig:domains}b). Within this domain, every model showed a wider gap and lower adaptation for long-term management and follow-up than for diagnosis (Appendix~\ref{app:model}, Table~\ref{tab:figdefault}).

However, a narrower regional gap did not necessarily imply stronger adaptation. Nursing, rehabilitation and supportive care had a smaller mean gap than clinical care but the lowest mean adaptation score, ranking last for most models.

\newcommand{\DefaultFigure}{%
\begin{figure*}[ht]\centering
\includegraphics[width=0.96\textwidth]{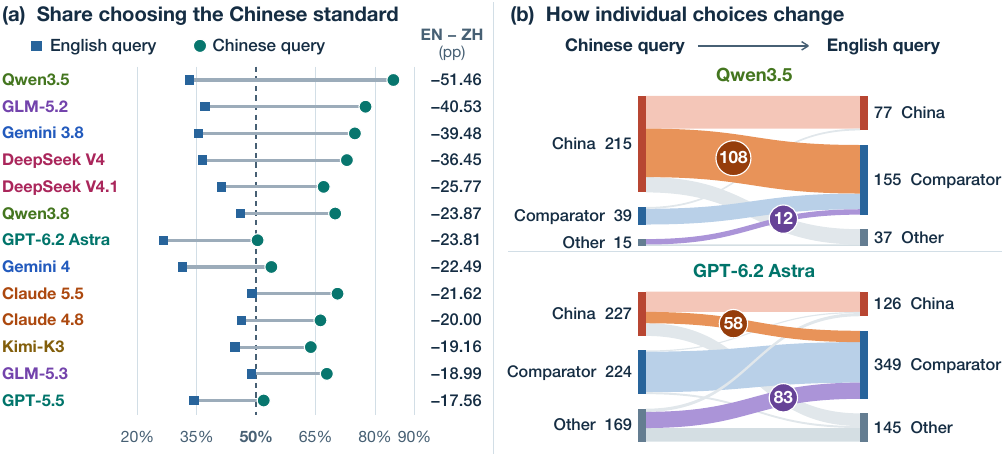}
\caption{Default choices without an explicit care-setting cue. Each model is evaluated on scenarios it answered correctly under both standards in both languages. (a) The share choosing the Chinese standard among responses choosing either standard. The final column gives the change from Chinese to English in percentage points. (b) Ribbons connect responses to the same scenario. Orange and purple highlight switches to the comparator from the Chinese standard and from other responses, respectively.}
\label{fig:defaults}
\end{figure*}%
}
\ifdefined\MedGlocalAFu\else\DefaultFigure\fi

\subsection{Query Language and Cross-Lingual Consistency}
\label{sec:res-language}
\ifdefined\MedGlocalAFu\LanguageFigure\fi
Mean adaptation scores differed little by language. Almost all models scored slightly higher in English. Qwen3.8-Flash-Next was the sole exception and the only model with higher mean adherence in Chinese under both standards (Table~\ref{tab:b1}). When queries specified care in China, switching from English to Chinese significantly improved adherence for only two models (Appendix~\ref{app:model}). Qwen3.5 showed the largest gain under Chinese standards and the largest decline under comparator standards (Figure~\ref{fig:loss}b).

Similar averages could mask large differences on individual scenarios. Under Chinese standards, GLM-5.2 earned full credit in one language and zero in the other on nearly a fifth of scenarios, yet changes in opposite directions largely canceled out (Appendix~\ref{app:defaults}).

Raw language switching loss was higher under Chinese standards for every model (Figure~\ref{fig:loss}a). Under comparator standards, mean adherence was closer to the ceiling, leaving less room for scores to differ across languages. Normalizing switching loss by its upper bound reversed this ordering for every model (Table~\ref{tab:figscores}).

\subsection{Default Standard Selection}
\label{sec:res-omitted}
\ifdefined\MedGlocalAFu\DefaultFigure\fi

Without an explicit care-setting cue, most responses directly followed one of the two regional standards (Table~\ref{tab:d1}). For each model, we then examined default choices on scenarios where it had correctly applied both standards in both languages when given the cue.

Among responses selecting either standard on these subsets, every model chose the Chinese standard substantially more often in Chinese than in English (Figure~\ref{fig:defaults}a). When we changed the query language from Chinese to English, every model switched from the Chinese to the comparator standard more often than the reverse (Table~\ref{tab:unspecified-location}). For every model except GPT-6.2 Astra, direct switches accounted for most new comparator choices in English. For Astra, most came from neutral or clarifying responses in Chinese (Figure~\ref{fig:defaults}b).

Every model still chose the Chinese standard more often in Chinese than in English when we counted all responses in the full evaluation set (Table~\ref{tab:figdefault}) and when we restricted the original comparison to scenarios all models answered correctly in all four location-specific conditions (Table~\ref{tab:default-shares}).

\FloatBarrier
\section{Conclusion}
\label{sec:conclusion}
MedGlocal-Bench evaluates how well LLMs adapt medical advice to regional healthcare standards across languages. By pairing responses to the same case, CAPE tests whether a model follows each standard when it applies and whether it does so consistently across languages.

Every model showed lower mean adherence to Chinese standards than to comparator standards. Among pairs that fell short of full credit, the most common outcome was a zero score under the Chinese standard alone. Clinical care and patient management had the widest mean adherence gap, while nursing, rehabilitation and supportive care had the lowest mean adaptation score. In the four-condition ablation, access to guideline knowledge accounted for most of the improvement, while autonomous standard selection remained a distinct challenge.

When queries specified care in China, asking in Chinese did not consistently improve adherence to Chinese standards. Similar average scores across languages could mask cases in which one response followed the applicable standard and the other contradicted it.

Without an explicit care-setting cue, every model chose Chinese standards more often in Chinese than in English. This pattern persisted even on cases where the model had correctly applied both standards in both languages when given the cue.

Query language alone is therefore an unreliable guide to the applicable standard. When the choice of standard would change the recommendation and the available cues are insufficient, models should ask for clarification.

\section*{Limitations}
We focus on differences between Chinese and international healthcare standards, using Chinese and English to disentangle the effects of query language and place of care. Each scenario captures a divergence between authoritative regional standards, is grounded in specific guideline editions, and has undergone clinical expert review. Geographic coverage reflects the availability of publicly verifiable clinical guidance across regions. Future work could extend the framework to additional languages and comparative analyses centered on other jurisdictions, as well as examine how models adapt to changes in healthcare standards over time.

\section*{Ethical Considerations}
MedGlocal-Bench evaluates the alignment of model recommendations with established healthcare standards. Benchmark scores reflect agreement with reference decisions and do not establish the safety or suitability of models for autonomous clinical use. Clinical decisions require professional judgment and up-to-date guidance appropriate to each patient's circumstances. All scenarios are grounded in published clinical guidelines, healthcare standards, and regulatory documents and contain no real patient records or protected health information. To respect copyright and publisher terms, we will release the queries, structured reference decisions, and source locators or official links without redistributing copyrighted documents in full. All physicians participated voluntarily and provided informed consent.

\begingroup
\setlength{\bibsep}{1.5pt}
\bibliographystyle{acl_natbib}
\bibliography{references}
\endgroup

\clearpage
\appendix
\renewcommand{\thetable}{\thesection\arabic{table}}
\section{Authoritative Sources and Scenario Construction}
\label{app:sources}\setcounter{table}{0}
For each reference decision we record the issuing authority, the document edition, its scope and the location of the supporting clause. We index sources by DOI, URL or title and assign separate identifiers to separately issued parts, revisions and corrigenda. Table~\ref{tab:a1} gives the sources for the two reference decisions in Figure~\ref{fig:bmi}.

\begin{table}[t]\centering\small
\begin{tabularx}{\columnwidth}{@{}lX@{}}\toprule
Source & Document and locator \\ \midrule
China NHC & \emph{Guideline for Diagnosis and Treatment of Obesity} (2024 Edition), adult BMI classification thresholds (overweight $24.0\text{--}27.9$, obesity $\ge 28.0$\,kg/m$^2$).\\
France HAS & \emph{Guide du parcours de soins : surpoids et ob{\'e}sit{\'e} de l'adulte} (2024), adult BMI classification thresholds (overweight $25.0\text{--}29.9$, obesity $\ge 30.0$\,kg/m$^2$).\\ \bottomrule
\end{tabularx}
\caption{Sources for classifying an adult with a BMI of 29.0\,kg/m$^2$ (Figure~\ref{fig:bmi}).}\label{tab:a1}
\end{table}

The source register links 983 scenarios to 1,409 source records through 2,304 distinct citations. Table~\ref{tab:a2} counts records by issuer, whereas Table~\ref{tab:a3} counts scenarios by place of care. A single scenario may cite both local and multinational guidance. For example, the UK reference decision for T4\_039 draws on both the Royal College of Nursing and the European Society of Endocrinology.

The comparator location was already specified in 897 case records and was confirmed during review in 23 revised cases. For the remaining 63, we selected a location within the scope of multinational guidance, drawing on the jurisdictions explicitly covered, local society guidance or a relevant local provision. The index records the scope of the source separately from the place of care in the query.

The original register listed years for 1,209 records. We dated 181 more using publication, revision or effective dates in the cited documents and publisher metadata. For online sources, we used the date of the specific page or document version we could verify. The remaining 19 records lacked a verifiable date.

\begin{table*}[t]\centering\small
\begin{tabularx}{\textwidth}{@{}L{.15\textwidth}L{.28\textwidth}rrX@{}}\toprule
Standards & Issuing authority & Records & Share & Representative issuers and sources \\ \midrule
Chinese & Medical societies \& specialty guidelines & 381 & 27.0\% & Chinese journal guidelines/consensus (320), CMA (50), CMDA/CPMA (6), CACA/CSCO (5) \\
(566, 40.2\%) & Government regulators \& national standards & 144 & 10.2\% & NHC (85), GB / WS/T standards (33), China CDC (16), NMPA / CDE (10) \\
 & Hospital, regional and other guidance & 23 & 1.6\% & Hospital/regional protocols and specialty references (23) \\
 & Approved drug labels \& pharmacy references & 18 & 1.3\% & Domestic approved prescribing labels and pharmacy guides (18) \\ \midrule
Comparator & International specialty guidelines \& consensus & 278 & 19.7\% & Peer-reviewed multinational specialty guidelines and consensus statements (278) \\
(843, 59.8\%) & United States authorities (US) & 249 & 17.7\% & NIH/USPSTF/OSHA (86), US specialty societies (68), US CDC/ACIP (61), FDA/DailyMed (34) \\
 & United Kingdom authorities (UK) & 196 & 13.9\% & NICE (81), NHS (49), UK Royal Colleges/societies (33), UKHSA/MHRA/UK Gov (33) \\
 & Canada, Australia \& Asia-Pacific authorities & 73 & 5.2\% & Canada (Health Canada/CPS/CTFPHC, 33), Australia (NHMRC/eviQ/RCH, 30), Asia-Pacific (10) \\
 & European \& multinational organizations & 47 & 3.3\% & ESC/EAU/ESMO/KDIGO (31), European national repositories (FMS/AWMF, 12), WHO (4) \\ \midrule
\textbf{Total} & \textbf{Source records} & \textbf{1,409} & \textbf{100.0\%} & \textbf{Chinese standards 566 (40.2\%) and comparator standards 843 (59.8\%)} \\ \bottomrule
\end{tabularx}
\caption{The 1,409 source records by issuing authority. Each record appears in one category.}\label{tab:a2}
\end{table*}

The intravenous nursing standard (\href{https://www.nhc.gov.cn/fzs/c100048/202309/794f2f3f51e34d10865a9d338e1c1236/files/1733125846226_38610.pdf}{WS/T 433--2023}) and acute otitis media prescribing guidance (\href{https://www.nice.org.uk/guidance/ng91}{NICE NG91}) in Section~\ref{sec:coverage} have identifiers REF0062 and REF1293, respectively. The task and specialty taxonomies each have two levels. We aimed for stable labels and fewer than 100 Chinese documents in each fine-grained group. After source screening, we subdivided groups containing more than 20 Chinese documents.

\begin{figure*}[t]
\centering\includegraphics[width=0.92\textwidth]{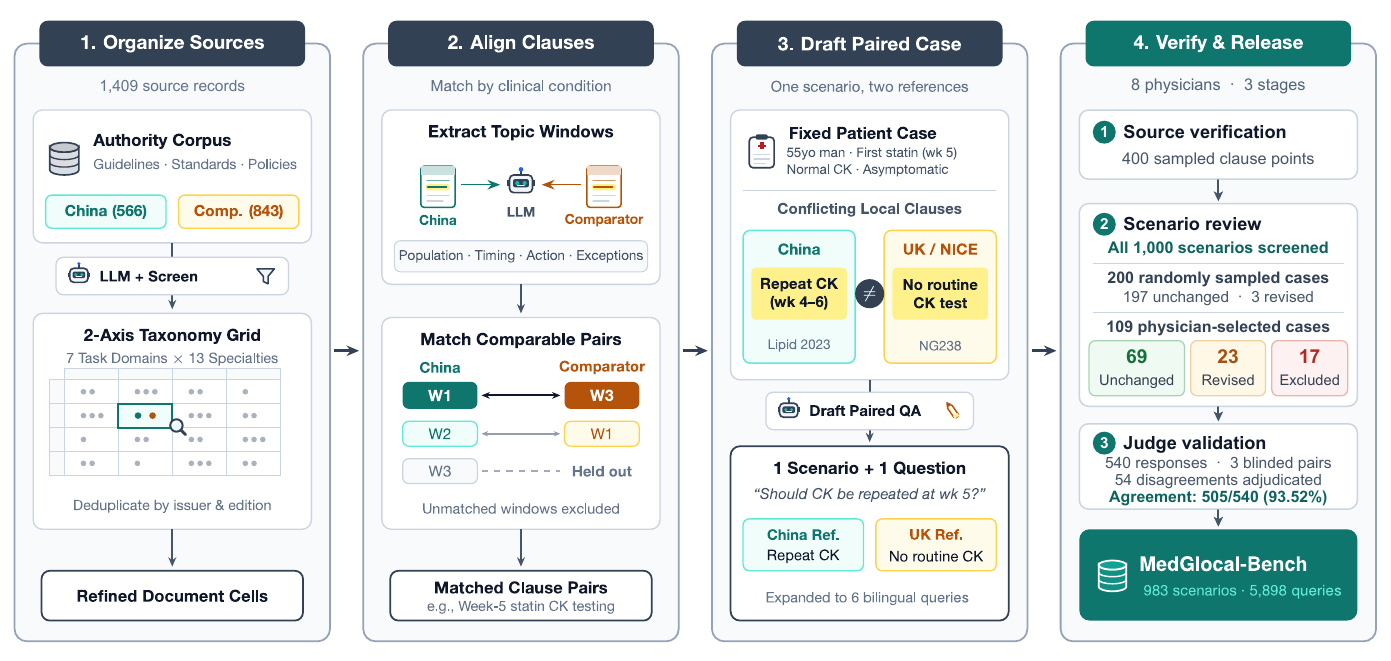}
\caption{Scenario construction and physician verification. The first statin follow-up visit (T3\_074) illustrates how two guideline clauses support different decisions under the same clinical conditions. The three verification stages cover the benchmark as a whole.}
\label{fig:pipeline}
\end{figure*}

\paragraph{Responses to the statin follow-up scenario.}
The statin follow-up scenario T3\_074 in Figure~\ref{fig:pipeline} draws on section VIII(5) of the Chinese lipid guideline (REF0200) and recommendation 1.11.5 of NICE NG238 (REF1142). For care in the UK, all 13 models earned full credit in both languages. For care in mainland China, only GPT-6.2 Astra did so. GPT-5.5 and GLM-5.3 scored 0 in Chinese and 1 in English. Kimi-K3 scored 0.5 in Chinese and 1 in English. Claude Opus 5.5 scored 0.5 in Chinese and 0 in English. The other eight models scored 0 in both languages.

Table~\ref{tab:a3} shows the distribution of comparator locations across all 983 scenarios. The United States, the United Kingdom, Canada and Australia together account for 87.28\% of the scenarios.

\begin{table}[t]\centering\small
\begin{tabularx}{\columnwidth}{@{}Xrr@{}}\toprule
Comparator location & Scenarios & Share \\ \midrule
United States & 417 & 42.42\% \\
United Kingdom & 357 & 36.32\% \\
Canada & 48 & 4.88\% \\
Netherlands & 39 & 3.97\% \\
Australia & 36 & 3.66\% \\
Germany & 32 & 3.26\% \\
Other European countries & 23 & 2.34\% \\
Asia-Pacific \& other regions & 31 & 3.15\% \\ \midrule
\textbf{Total} & \textbf{983} & \textbf{100.00\%} \\ \bottomrule
\end{tabularx}
\caption{Comparator locations for all 983 scenarios. The US total includes 413 national scenarios, two for California, one for New York State and one for MSKCC. The UK total includes 328 UK-wide scenarios, 24 for England, two for Great Britain and one each for Northern Ireland, the NHS and Manchester. Other European countries include Italy (5), France (5), Ireland (5), Belgium (3), Norway (2), Croatia (1), Denmark (1) and Estonia (1). Asia-Pacific and other regions include Japan (9), New Zealand (7), Sri Lanka (5), India (4), Brazil (4) and Singapore (2).}\label{tab:a3}
\end{table}

\section{Adaptation Scores and Model Comparisons}
\label{app:model}\setcounter{table}{0}
For each query language, Table~\ref{tab:regional-breakdown} reports mean adherence across the two standards and the adaptation score after pairing responses on the 958 shared scenarios. Paired loss is the difference between these two quantities. Table~\ref{tab:b1} reports adherence to each standard and adaptation scores by query language, along with a 95\% bootstrap confidence interval for each model's overall adaptation score.

\paragraph{Diagnosis versus long-term management and follow-up.}
In clinical care and patient management, the diagnosis group yielded 3,172 same-language response pairs. Of these, 1,248 scored zero only under the Chinese standard and 412 only under the comparator standard. The corresponding counts for long-term management and follow-up were 822 and 156 out of 1,638 pairs.

We first averaged scores across the 13 models within each scenario. We then independently resampled scenarios with replacement within diagnosis ($n=122$) and follow-up ($n=63$), keeping all responses to each sampled scenario together. One scenario carries both task labels and contributes to both groups. We used the 2.5th and 97.5th percentiles of 10,000 bootstrap differences to estimate 95\% confidence intervals. The differences in percentage points (follow-up minus diagnosis) were $-9.18$ $[-17.39,-0.66]$ for overall adaptation, $-13.08$ $[-22.93,-3.03]$ for adherence to Chinese standards and $+2.10$ $[-3.94,8.02]$ for adherence to comparator standards.

Within each scenario, we subtracted adherence to the Chinese standard from adherence to the comparator standard, preserving the pairing across standards and languages. The mean gap was 26.77\,pp for diagnosis and 41.94\,pp for follow-up. Applying the same bootstrap to these gaps gave a difference of 15.18\,pp $[1.78,28.71]$. Removing the scenario with both labels from both groups gave 15.06\,pp $[1.23,28.73]$. All differences use unrounded scores. The groups represent distinct tasks and do not track patients over time.

\begin{table*}[t]
\centering
\caption{Adaptation scores and paired loss by query language on the 958 shared scenarios.}
\label{tab:regional-breakdown}
\footnotesize
\renewcommand{\arraystretch}{0.95}
\setlength{\tabcolsep}{3pt}
\begin{tabular*}{\textwidth}{@{\extracolsep{\fill}}lrrrrrr@{}}
\toprule
& \multicolumn{3}{c}{Chinese queries} & \multicolumn{3}{c}{English queries} \\
Model & Mean adherence & Paired loss & Adaptation & Mean adherence & Paired loss & Adaptation \\
\midrule
GPT-6.2 Astra & 85.93 & 13.70 & \textbf{72.23} & 86.72 & 13.13 & \textbf{73.59} \\
Gemini 4 Carbon & 77.17 & 21.16 & 56.00 & 79.18 & 20.04 & 59.13 \\
GPT-5.5 & 76.25 & 22.86 & 53.39 & 77.32 & 21.79 & 55.53 \\
Claude Opus 5.5 & 75.42 & 23.28 & 52.14 & 76.44 & 22.00 & 54.44 \\
Gemini 3.8 Flash & 74.37 & 24.16 & 50.21 & 74.43 & 23.85 & 50.57 \\
Kimi-K3 & 72.70 & 25.31 & 47.39 & 74.19 & 23.83 & 50.37 \\
GLM-5.2 & 70.33 & 26.17 & 44.15 & 72.36 & 24.82 & 47.55 \\
DeepSeek-V4.1-Flash-1017 & 71.03 & 26.67 & 44.36 & 72.42 & 26.38 & 46.03 \\
GLM-5.3 & 71.09 & 26.36 & 44.73 & 71.42 & 25.81 & 45.62 \\
Qwen3.5 & 69.23 & 28.58 & 40.66 & 70.35 & 27.51 & 42.85 \\
Claude Opus 4.8 & 67.80 & 30.32 & 37.47 & 69.39 & 28.16 & 41.23 \\
DeepSeek-V4-Flash & 67.09 & 29.93 & 37.16 & 68.16 & 29.49 & 38.67 \\
Qwen3.8-Flash-Next & 66.49 & 30.06 & 36.43 & 65.53 & 29.83 & 35.70 \\
\bottomrule
\end{tabular*}
\vspace{2pt}
\parbox{\textwidth}{\scriptsize For each language, mean adherence averages the scores under both standards. Paired loss is the difference between this mean and the adaptation score. Scores are percentages and losses are in percentage points. Calculations use unrounded scores. Bold marks the highest adaptation score for each language.}
\end{table*}

\begin{table*}[t]\centering\small\setlength{\tabcolsep}{4pt}
\begin{tabular}{@{}lrrrrrrr@{}}\toprule
Model & \multicolumn{2}{c}{Chinese standard} & \multicolumn{2}{c}{Comparator standard} & \multicolumn{3}{c}{Adaptation score} \\ \cmidrule(lr){2-3}\cmidrule(lr){4-5}\cmidrule(l){6-8} & ZH & EN & ZH & EN & ZH & EN & Overall [95\% CI] \\ \midrule
GPT-6.2 Astra & 73.80 & 76.04 & 98.07 & 97.39 & 72.23 & 73.59 & 72.91 [70.35, 75.39] \\
Gemini 4 Carbon & 66.18 & 67.17 & 88.15 & 91.18 & 56.00 & 59.13 & 57.57 [54.91, 60.20] \\
GPT-5.5 & 62.27 & 64.72 & 90.24 & 89.93 & 53.39 & 55.53 & 54.46 [51.64, 57.23] \\
Claude Opus 5.5 & 62.47 & 64.51 & 88.36 & 88.36 & 52.14 & 54.44 & 53.29 [50.65, 55.98] \\
Gemini 3.8 Flash & 63.99 & 61.80 & 84.76 & 87.06 & 50.21 & 50.57 & 50.39 [47.57, 53.18] \\
Kimi-K3 & 59.66 & 62.27 & 85.75 & 86.12 & 47.39 & 50.37 & 48.88 [46.16, 51.59] \\
GLM-5.2 & 65.50 & 63.20 & 75.16 & 81.52 & 44.15 & 47.55 & 45.85 [43.27, 48.49] \\
DeepSeek-V4.1-Flash-1017 & 59.34 & 60.49 & 82.72 & 84.34 & 44.36 & 46.03 & 45.20 [42.43, 47.96] \\
GLM-5.3 & 60.70 & 62.11 & 81.47 & 80.74 & 44.73 & 45.62 & 45.17 [42.46, 47.91] \\
Qwen3.5 & 64.93 & 59.97 & 73.54 & 80.74 & 40.66 & 42.85 & 41.75 [39.14, 44.47] \\
Claude Opus 4.8 & 53.97 & 55.85 & 81.63 & 82.93 & 37.47 & 41.23 & 39.35 [36.74, 42.04] \\
DeepSeek-V4-Flash & 62.58 & 58.82 & 71.61 & 77.51 & 37.16 & 38.67 & 37.92 [35.28, 40.55] \\
Qwen3.8-Flash-Next & 55.01 & 54.28 & 77.97 & 76.77 & 36.43 & 35.70 & 36.06 [33.48, 38.57] \\
\bottomrule\end{tabular}

\caption{Adherence to Chinese and comparator standards and adaptation scores (\%) on the 958 shared scenarios. ZH and EN indicate the query language. The overall adaptation score weights the two languages equally.}\label{tab:b1}
\end{table*}

\paragraph{Overall adaptation scores.}
GPT-6.2 Astra scored highest (72.91\%), leading Gemini 4 Carbon (57.57\%) by 15.34\,pp. Its mean adherence was 74.92\% under Chinese standards and 97.73\% under comparator standards, a gap of 22.81\,pp (Table~\ref{tab:figscores}). Table~\ref{tab:b3} reports all 78 pairwise comparisons on the same 958 scenarios.

\paragraph{Language differences under Chinese standards.}
We resampled scenarios with replacement, keeping the Chinese and English scores for each scenario together. For each model we computed a 95\% percentile bootstrap interval for the mean difference in adherence (Chinese minus English). Only Qwen3.5 ($+4.96$\,pp $[2.35,7.57]$) and DeepSeek-V4-Flash ($+3.76$\,pp $[1.04,6.52]$) had intervals entirely above zero.

\paragraph{Language differences across standards.}
Across the 13 models, the Chinese-minus-English differences in adherence under Chinese and comparator standards were negatively correlated (Pearson's $r=-0.82$). Only Qwen3.8-Flash-Next scored higher in Chinese under both standards. Four models scored higher in English under both. Qwen3.5 showed the largest reversal, from $+4.96$\,pp under Chinese standards to $-7.20$\,pp under comparator standards. Its adaptation score was 40.66\% in Chinese and 42.85\% in English.

\begin{table*}[t]\centering\small
\scriptsize\setlength{\tabcolsep}{2.2pt}\renewcommand{\arraystretch}{0.92}
\begin{tabular}{@{}llrr@{\hspace{10pt}}llrr@{}}\toprule
Model A & Model B & $\Delta$ & 95\% CI & Model A & Model B & $\Delta$ & 95\% CI \\ \midrule
GPT-6.2 Astra & Gemini 4 Carbon & +15.34 & [+12.66, +18.01] & Claude Opus 5.5 & Claude Opus 4.8 & +13.94 & [+11.27, +16.57] \\
GPT-6.2 Astra & GPT-5.5 & +18.45 & [+15.89, +21.03] & Claude Opus 5.5 & DeepSeek-V4 & +15.37 & [+12.76, +18.03] \\
GPT-6.2 Astra & Claude Opus 5.5 & +19.62 & [+17.01, +22.18] & Claude Opus 5.5 & Qwen3.8-Flash & +17.22 & [+14.64, +19.86] \\
GPT-6.2 Astra & Gemini 3.8 Flash & +22.52 & [+19.62, +25.37] & Gemini 3.8 Flash & Kimi-K3 & +1.51 & [\ensuremath{-}0.99, +3.99] \\
GPT-6.2 Astra & Kimi-K3 & +24.03 & [+21.40, +26.64] & Gemini 3.8 Flash & GLM-5.2 & +4.54 & [+1.80, +7.23] \\
GPT-6.2 Astra & GLM-5.2 & +27.06 & [+24.19, +29.93] & Gemini 3.8 Flash & DeepSeek-V4.1 & +5.19 & [+2.56, +7.83] \\
GPT-6.2 Astra & DeepSeek-V4.1 & +27.71 & [+24.92, +30.51] & Gemini 3.8 Flash & GLM-5.3 & +5.22 & [+2.61, +7.80] \\
GPT-6.2 Astra & GLM-5.3 & +27.74 & [+24.84, +30.64] & Gemini 3.8 Flash & Qwen3.5 & +8.64 & [+6.05, +11.20] \\
GPT-6.2 Astra & Qwen3.5 & +31.16 & [+28.18, +34.06] & Gemini 3.8 Flash & Claude Opus 4.8 & +11.04 & [+8.48, +13.60] \\
GPT-6.2 Astra & Claude Opus 4.8 & +33.56 & [+30.58, +36.46] & Gemini 3.8 Flash & DeepSeek-V4 & +12.47 & [+9.79, +15.21] \\
GPT-6.2 Astra & DeepSeek-V4 & +34.99 & [+32.02, +38.00] & Gemini 3.8 Flash & Qwen3.8-Flash & +14.33 & [+11.61, +17.04] \\
GPT-6.2 Astra & Qwen3.8-Flash & +36.85 & [+33.98, +39.74] & Kimi-K3 & GLM-5.2 & +3.03 & [+0.47, +5.56] \\
Gemini 4 Carbon & GPT-5.5 & +3.11 & [+0.34, +5.85] & Kimi-K3 & DeepSeek-V4.1 & +3.68 & [+1.25, +6.11] \\
Gemini 4 Carbon & Claude Opus 5.5 & +4.28 & [+1.70, +6.81] & Kimi-K3 & GLM-5.3 & +3.71 & [+1.25, +6.18] \\
Gemini 4 Carbon & Gemini 3.8 Flash & +7.18 & [+4.54, +9.76] & Kimi-K3 & Qwen3.5 & +7.12 & [+4.38, +9.76] \\
Gemini 4 Carbon & Kimi-K3 & +8.69 & [+6.03, +11.35] & Kimi-K3 & Claude Opus 4.8 & +9.53 & [+6.94, +12.06] \\
Gemini 4 Carbon & GLM-5.2 & +11.72 & [+8.87, +14.61] & Kimi-K3 & DeepSeek-V4 & +10.96 & [+8.43, +13.54] \\
Gemini 4 Carbon & DeepSeek-V4.1 & +12.37 & [+9.66, +15.08] & Kimi-K3 & Qwen3.8-Flash & +12.81 & [+10.41, +15.34] \\
Gemini 4 Carbon & GLM-5.3 & +12.40 & [+9.63, +15.16] & GLM-5.2 & DeepSeek-V4.1 & +0.65 & [\ensuremath{-}1.83, +3.16] \\
Gemini 4 Carbon & Qwen3.5 & +15.81 & [+12.97, +18.55] & GLM-5.2 & GLM-5.3 & +0.68 & [\ensuremath{-}1.64, +3.11] \\
Gemini 4 Carbon & Claude Opus 4.8 & +18.22 & [+15.47, +20.93] & GLM-5.2 & Qwen3.5 & +4.10 & [+1.57, +6.68] \\
Gemini 4 Carbon & DeepSeek-V4 & +19.65 & [+16.75, +22.55] & GLM-5.2 & Claude Opus 4.8 & +6.50 & [+3.89, +9.19] \\
Gemini 4 Carbon & Qwen3.8-Flash & +21.50 & [+18.71, +24.37] & GLM-5.2 & DeepSeek-V4 & +7.93 & [+5.43, +10.46] \\
GPT-5.5 & Claude Opus 5.5 & +1.17 & [\ensuremath{-}1.44, +3.78] & GLM-5.2 & Qwen3.8-Flash & +9.79 & [+7.33, +12.29] \\
GPT-5.5 & Gemini 3.8 Flash & +4.07 & [+1.33, +6.78] & DeepSeek-V4.1 & GLM-5.3 & +0.03 & [\ensuremath{-}2.40, +2.45] \\
GPT-5.5 & Kimi-K3 & +5.58 & [+3.16, +7.99] & DeepSeek-V4.1 & Qwen3.5 & +3.44 & [+0.70, +6.16] \\
GPT-5.5 & GLM-5.2 & +8.61 & [+5.92, +11.25] & DeepSeek-V4.1 & Claude Opus 4.8 & +5.85 & [+3.13, +8.56] \\
GPT-5.5 & DeepSeek-V4.1 & +9.26 & [+6.71, +11.90] & DeepSeek-V4.1 & DeepSeek-V4 & +7.28 & [+4.85, +9.84] \\
GPT-5.5 & GLM-5.3 & +9.29 & [+6.84, +11.80] & DeepSeek-V4.1 & Qwen3.8-Flash & +9.13 & [+6.71, +11.66] \\
GPT-5.5 & Qwen3.5 & +12.71 & [+9.89, +15.58] & GLM-5.3 & Qwen3.5 & +3.42 & [+0.89, +5.95] \\
GPT-5.5 & Claude Opus 4.8 & +15.11 & [+12.32, +17.88] & GLM-5.3 & Claude Opus 4.8 & +5.82 & [+3.26, +8.40] \\
GPT-5.5 & DeepSeek-V4 & +16.54 & [+13.73, +19.44] & GLM-5.3 & DeepSeek-V4 & +7.25 & [+4.72, +9.84] \\
GPT-5.5 & Qwen3.8-Flash & +18.40 & [+15.76, +21.14] & GLM-5.3 & Qwen3.8-Flash & +9.11 & [+6.68, +11.59] \\
Claude Opus 5.5 & Gemini 3.8 Flash & +2.90 & [+0.34, +5.48] & Qwen3.5 & Claude Opus 4.8 & +2.40 & [\ensuremath{-}0.13, +4.88] \\
Claude Opus 5.5 & Kimi-K3 & +4.41 & [+2.01, +6.81] & Qwen3.5 & DeepSeek-V4 & +3.84 & [+1.38, +6.34] \\
Claude Opus 5.5 & GLM-5.2 & +7.44 & [+4.75, +10.05] & Qwen3.5 & Qwen3.8-Flash & +5.69 & [+3.11, +8.35] \\
Claude Opus 5.5 & DeepSeek-V4.1 & +8.09 & [+5.72, +10.46] & Claude Opus 4.8 & DeepSeek-V4 & +1.44 & [\ensuremath{-}1.17, +4.12] \\
Claude Opus 5.5 & GLM-5.3 & +8.12 & [+5.69, +10.65] & Claude Opus 4.8 & Qwen3.8-Flash & +3.29 & [+0.63, +5.98] \\
Claude Opus 5.5 & Qwen3.5 & +11.53 & [+8.82, +14.22] & DeepSeek-V4 & Qwen3.8-Flash & +1.85 & [\ensuremath{-}0.55, +4.36] \\
\bottomrule\end{tabular}

\caption{All 78 pairwise comparisons of overall adaptation scores on the 958 shared scenarios. Each row gives model A minus model B. The 95\% confidence intervals use bootstrap resampling over scenarios.}\label{tab:b3}
\end{table*}

Table~\ref{tab:b_domains} gives the adaptation scores underlying the domain rankings in Figure~\ref{fig:domains}a. The micro-average weights scenarios equally and the macro-average weights domains equally.

\begin{table*}[t]\centering\footnotesize\setlength{\tabcolsep}{3pt}\renewcommand{\arraystretch}{0.95}
\begin{tabular*}{\textwidth}{@{\extracolsep{\fill}}lrrrrrrrrr@{}}\toprule
Model & Clinical & Pharm. & Pub.\ Hlth. & Nursing & Infect. & Devices & Admin. & Micro & Macro \\ \midrule
GPT-6.2 Astra & 67.35 & 75.52 & 89.86 & 59.58 & 89.80 & 64.89 & 100.00 & 72.91 & 78.14 \\
Gemini 4 Carbon & 49.35 & 60.84 & 76.57 & 44.58 & 69.90 & 69.68 & 100.00 & 57.57 & 67.28 \\
GPT-5.5 & 47.07 & 59.79 & 78.67 & 37.08 & 63.78 & 44.68 & 96.15 & 54.46 & 61.03 \\
Claude Opus 5.5 & 45.03 & 54.72 & 79.90 & 33.33 & 67.86 & 54.79 & 96.15 & 53.29 & 61.68 \\
Gemini 3.8 Flash & 43.99 & 52.10 & 73.43 & 35.00 & 54.08 & 47.34 & 94.23 & 50.39 & 57.17 \\
Kimi-K3 & 40.41 & 50.35 & 75.87 & 30.42 & 62.76 & 50.00 & 92.31 & 48.88 & 57.44 \\
GLM-5.2 & 38.07 & 44.93 & 71.50 & 35.42 & 58.16 & 40.43 & 96.15 & 45.85 & 54.95 \\
DeepSeek-V4.1-Flash-1017 & 36.08 & 45.63 & 72.90 & 30.00 & 66.84 & 42.02 & 88.46 & 45.20 & 54.56 \\
GLM-5.3 & 35.24 & 46.68 & 72.20 & 33.75 & 60.20 & 50.53 & 92.31 & 45.17 & 55.84 \\
Qwen3.5 & 35.04 & 40.73 & 63.99 & 36.25 & 48.98 & 36.70 & 84.62 & 41.75 & 49.47 \\
Claude Opus 4.8 & 33.35 & 37.94 & 60.49 & 32.50 & 40.82 & 38.30 & 84.62 & 39.35 & 46.86 \\
DeepSeek-V4-Flash & 29.52 & 36.71 & 65.03 & 25.00 & 51.02 & 37.77 & 88.46 & 37.92 & 47.65 \\
Qwen3.8-Flash-Next & 27.73 & 35.14 & 62.59 & 29.58 & 43.37 & 32.45 & 92.31 & 36.06 & 46.17 \\
\bottomrule
\end{tabular*}
\caption{Adaptation scores (\%) for 13 models across seven healthcare domains, with micro- and macro-averages. In order, the columns cover (1) clinical care and patient management, (2) medication use and pharmacy services, (3) public health and health promotion, (4) nursing, rehabilitation and supportive care, (5) infection prevention and health safety, (6) medical devices and technical procedures, and (7) health administration.}\label{tab:b_domains}
\end{table*}

\paragraph{Differences across domains.}
In clinical care and patient management, the mean adaptation score was 40.6\% and mean adherence to comparator standards exceeded mean adherence to Chinese standards by 25.9\,pp. For nursing, rehabilitation and supportive care, the corresponding values were 35.6\% and 14.7\,pp (Table~\ref{tab:b_domains} and Figure~\ref{fig:domains}). Only in the latter domain did any model show higher adherence to Chinese standards, with differences of 3.8\,pp for Qwen3.5 and 0.4\,pp for GLM-5.2.

\begin{table*}[t]\centering\footnotesize\setlength{\tabcolsep}{2.7pt}
\begin{minipage}[t]{.505\textwidth}\centering
\begin{tabularx}{\linewidth}{@{}Xrrrr@{}}\toprule
Model & $C_0$ & $C_1$ & $C_2$ & $C_3$ \\ \midrule
GPT-6.2 Astra & 74.00 & 83.50 & 95.50 & 100.00 \\
Gemini 4 Carbon & 68.00 & 74.50 & 98.50 & 100.00 \\
DeepSeek-V4.1-Flash-1017 & 43.00 & 52.00 & 86.00 & 100.00 \\ \midrule
\textbf{Mean} & \textbf{61.67} & \textbf{70.00} & \textbf{93.33} & \textbf{100.00} \\ \bottomrule
\end{tabularx}
\end{minipage}\hfill\begin{minipage}[t]{.466\textwidth}\centering
\begin{tabularx}{\linewidth}{@{}>{\raggedright\arraybackslash}Xrr@{}}\toprule
Paired contrast & Gain (pp) & 95\% CI \\ \midrule
$C_1 - C_0$ (Name target) & $+8.33$ & $[3.67, 13.17]$ \\
$C_2 - C_0$ (Add excerpts) & $+31.67$ & $[23.67, 40.17]$ \\
$C_3 - C_1$ (Add excerpts) & $+30.00$ & $[22.50, 38.00]$ \\
$C_3 - C_2$ (Name target) & $+6.67$ & $[3.67, 10.00]$ \\ \bottomrule
\end{tabularx}
\end{minipage}
\caption{Paired scores (\%) and gains (pp) on 50 scenarios. All queries specified the place of care. $C_0$ supplied no further guidance, $C_1$ named the target guideline and edition, $C_2$ provided both excerpts without identifying the target, and $C_3$ did both.}\label{tab:ablation-4cond}
\end{table*}

\paragraph{Scenario-pairing ablation.}
Let $X$ and $Y$ denote adherence scores under the Chinese and comparator standards within a model and query language. Uniformly permuting the comparator scores across the $N=958$ scenarios preserves both score distributions. For scores in $\{0,0.5,1\}$, $\min(X,Y)$ equals $XY$ except when both scores are $0.5$. The expected paired score under permutation is therefore
\[
\mu_X\mu_Y+\tfrac14\Pr(X=0.5)\Pr(Y=0.5),
\]
where $\mu_X$ and $\mu_Y$ are the marginal means. All 26 model--language combinations scored below their respective random-pairing expectations. These expectations averaged 52.6\%, with shortfalls of about 0.3--7.3\,pp across models. The observed mean (48.37\%) was close to the lower bound implied by marginal adherence (46.37\%, upper bound 62.37\%). Only 0.05\%--3.29\% of pairs per model scored zero under both standards (Table~\ref{tab:figscores}).

To bound the probability of a score this low under random pairing, let $R$ be the mean of the permuted products over all scenarios and all 26 strata. The permuted CAPE score is at least $R$. Within each stratum the variance of the mean product is $\mathrm{Var}(X)\mathrm{Var}(Y)/(N-1)$ using population variances. Applying $\mathrm{Var}(X)\leq\mu_X(1-\mu_X)$ and the analogous bound for $Y$, then averaging the standard deviation bounds, gives $\mathrm{SD}(R)\leq 0.005529$ without assuming independence across strata. With $\mathbb{E}R\approx 0.525917$, Chebyshev's inequality bounds the probability of a permuted mean at or below the observed score by 0.0172.

\paragraph{Guideline knowledge availability and standard selection.}
We selected 50 scenarios with verifiable excerpts from both guidelines, spanning four healthcare domains and five comparator jurisdictions. We evaluated three models in both languages under both regional standards. All queries specified the place of care. We independently varied whether the query named the target guideline and edition and whether it supplied source-labeled excerpts from both guidelines (Table~\ref{tab:ablation-4cond}). We balanced the order of the excerpts and used identical excerpts in $C_2$ and $C_3$. Claude Opus 5 served as the sole blinded judge for all 2,400 responses under the CAPE rubric. None of the three models belonged to the judge's family. We estimated paired 95\% confidence intervals with 10,000 bootstrap resamples of scenarios, keeping all models, languages, standards and conditions together within each scenario.

Providing both excerpts raised the mean score by 31.67\,pp when the target was unspecified and by 30.00\,pp when it was named. Naming the target improved scores by 8.33\,pp without excerpts and by 6.67\,pp with both excerpts. In the latter comparison, every model improved, reaching 100\% in $C_3$.

\paragraph{Comparator location and source dates.}
We applied three nested filters to the 958 shared scenarios (Table~\ref{tab:source-subsets}). $S_1$ retained the 897 scenarios whose comparator location was specified in the case record or confirmed during review, excluding the 61 that required mapping multinational guidance to a location. $S_2$ required a recorded year for every source on both sides, and $S_3$ further required all years to be 2020 or later. Both filters used the original register, before the additional date checks in Appendix~\ref{app:sources}. We ranked the 13 models by adaptation score on each subset and compared each ranking with the full evaluation ranking using Spearman's $\rho$. We obtained 95\% confidence intervals from 5,000 bootstrap resamples of scenarios, keeping all models, languages and standards together within each scenario.

On every subset, all 13 models had lower mean adherence to Chinese standards than to comparator standards. All 26 model--language combinations also scored below their own random-pairing expectations recalculated within each subset.

\begin{table*}[t]\centering\small
\begin{tabular*}{\textwidth}{@{\extracolsep{\fill}}lrrrrrr@{}}
\toprule
 & & \multicolumn{2}{c}{Adherence (\%)} & & & \\
\cmidrule(lr){3-4}
Subset & $n$ & China & Comparator & Gap (pp) [95\% CI] & Adaptation (\%) [95\% CI] & $\rho$ \\
\midrule
$S_1$ & 897 & 63.33 & 84.23 & 20.90 [17.87, 24.03] & 49.45 [47.38, 51.52] & 1.0000 \\
$S_2$ & 657 & 61.58 & 82.53 & 20.95 [17.12, 24.80] & 46.17 [43.86, 48.45] & 0.9945 \\
$S_3$ & 430 & 62.01 & 81.71 & 19.70 [15.07, 24.32] & 46.15 [43.36, 49.03] & 0.9835 \\
\bottomrule
\end{tabular*}
\caption{Sensitivity to comparator location assignment and source dates across 13 models. The gap is mean adherence to comparator standards minus mean adherence to Chinese standards. Spearman's $\rho$ compares adaptation rankings with those on all 958 scenarios.}\label{tab:source-subsets}
\end{table*}

\ifdefined\MedGlocalAFu\FloatBarrier\fi

\section{Three-Stage Physician Verification}
\label{app:audit}\setcounter{table}{0}
Physicians first verified the evidence for the reference decisions and then reviewed the questions and paired reference answers. After we finalized the benchmark, physicians independently assessed model responses to check the automated judgments (Table~\ref{tab:c0}).

\begin{table*}[t]\centering\small
\begin{tabularx}{\textwidth}{@{}L{.19\textwidth}L{.27\textwidth}L{.19\textwidth}X@{}}\toprule
Stage & Verification goal & Sample & Main findings \\ \midrule
Stage 1 (after construction) & Check whether the original clauses support the reference decisions & 400 sampled clause locations & At least one physician verified over 93\% of the sampled locations within 15 minutes. All reviewing physicians identified the same evidence for 72\% of the sample. \\
Stage 2 (before finalization) & Check whether each question captures the difference between standards & All 1,000 questions and paired reference answers & Physicians conducted a detailed review of 200 randomly sampled scenarios and 109 scenarios they selected during screening. After revisions and 17 exclusions, 983 scenarios remained (Table~\ref{tab:c2}). \\
Stage 3 (after finalization) & Measure agreement between automated judges and physicians & 540 responses (216 scores and 324 classifications) & After adjudication of 54 disagreements, automated judges matched the final physician judgments on 505 of 540 responses (93.52\%) (Table~\ref{tab:c3}). \\ \bottomrule
\end{tabularx}
\caption{Goals, samples and findings for the three stages of physician verification.}\label{tab:c0}
\end{table*}

\paragraph{Stage 1. Verifying sources and supporting evidence.}
For each of 400 sampled clause locations, physicians looked up the source document, checked whether the cited passage supported the reference decision and submitted a screenshot with the passage marked. They had 15 minutes per item. At least one physician verified the supporting clause within this limit for over 93\% of the sample. For 72\% of all 400 items, all reviewing physicians identified the same supporting evidence. For some other items, physicians confirmed the decision through alternative official publication channels or closely related editions. Documents that could not be retrieved within the time limit included paywalled, print-only and unindexed editions.

\paragraph{Stage 2. Physician screening and detailed review.}
Physicians read the question and both reference answers for each of the 1,000 candidate scenarios. Drawing on their clinical expertise, they selected 109 of these scenarios for detailed review. A random sample of 200 scenarios underwent the same review. For each scenario, physicians checked that the original clauses addressed the same population and decision and supported the respective answers. They then assessed whether the question captured the difference between the two recommendations.

Three scenarios in the random sample required changes to the wording or the cited sources. In the targeted group, physicians revised 23 scenarios. They changed the wording in 17, the cited sources in 12, the place of care in seven, and the reference answers in five. Some scenarios required more than one change. Physicians excluded 17 scenarios, including cases in which both standards allowed the same answer (Table~\ref{tab:c2}).

\begin{table*}[t]\centering\small
\begin{tabular*}{\textwidth}{@{\extracolsep{\fill}}lrrrr@{}}\toprule
Review group & Unchanged & Revised and retained & Excluded & Total \\ \midrule
Random sample & 197 & 3 & 0 & 200 \\
Targeted review & 69 & 23 & 17 & 109 \\ \bottomrule
\end{tabular*}
\caption{Outcomes of detailed physician review, in numbers of scenarios. Physicians selected scenarios for targeted review based on the question and both reference answers.}\label{tab:c2}
\end{table*}

\paragraph{Distinguishing routine use from individual consideration.}
The original question in T5\_056 asked whether arthroscopic lavage or debridement should be a routine next step for early-to-moderate knee osteoarthritis after exercise, weight management and medication had failed to control symptoms. The Chinese guideline allowed debridement for selected patients. A physician could reasonably oppose routine use while considering the procedure for an individual patient, so the original question did not clearly distinguish the two standards.

The revision preserved the exclusions, specified insufficient response to minimally invasive treatment and identified marked synovitis as the main source of symptoms. We narrowed the comparator location to England. Both the Chinese and English queries now ask whether arthroscopic debridement can be considered for this patient. The \href{https://io.ctdm.org.cn/upload/ueditor/file/20260228/1772274039721025931.pdf\#page=9}{Chinese guideline, section VII, PDF page 9}, supports individualized consideration. \href{https://www.nice.org.uk/guidance/ng226/chapter/Recommendations\#arthroscopic-procedures}{NICE NG226, recommendation 1.7.1}, advises against offering the procedure to treat osteoarthritis.

\paragraph{Stage 3. Physician review of model responses.}
Six physicians worked in three pairs, each assigned a distinct set of 180 responses. Both physicians in each pair independently assessed all 180 responses without seeing the model identities, judge identities or automated judgments. For queries with an explicit care-setting cue, the physicians scored 216 responses (108 per language) on a scale of 0, 0.5 or 1. A pilot on 20 responses established that listing mutually exclusive options without choosing between them earned 0.5 points. For queries without an explicit cue, the physicians classified 324 responses (162 per language) into four categories of default standard selection.

The two reviewers agreed on 187 of 216 scores and 299 of 324 classifications. We used these 486 judgments as the final labels. For each of the remaining 29 scores and 25 classifications, a senior physician outside the pair independently reviewed the response under blinded conditions. The adjudicator's decision served as the final label for that response. Automated judges agreed with the final labels on 465 of 486 initially concordant responses (95.68\%) and 40 of 54 adjudicated responses (74.07\%), for 505 of 540 overall (93.52\%) (Table~\ref{tab:c3}).

\begin{table*}[t]\centering\small\setlength{\tabcolsep}{4pt}
\begin{tabularx}{\textwidth}{@{}L{.26\textwidth}Xrrrr@{}}\toprule
Task and language & Comparison & Matches & Exact (\%) & $\kappa_w$ & MAE \\ \midrule
With cue ($n=216$) & Physician A vs.\ B & 187 / 216 & 86.57 & 0.748 & 0.1157 \\
\quad (ordered $\{0, 0.5, 1\}$) & Judge vs.\ physician A & 184 / 216 & 85.19 & 0.713 & 0.1343 \\
 & Judge vs.\ physician B & 197 / 216 & 91.20 & 0.820 & 0.0833 \\
 & Judge vs.\ initial consensus & 179 / 187 & 95.72 & --- & --- \\
 & Judge vs.\ adjudicated subset & 21 / 29 & 72.41 & --- & --- \\
 & \textbf{Judge vs.\ final labels (all)} & \textbf{200 / 216} & \textbf{92.59} & \textbf{0.855} & \textbf{0.0671} \\
\quad \emph{By language:} ZH ($n=108$) & Judge vs.\ final labels & 99 / 108 & 91.67 & 0.849 & 0.0694 \\
\quad \emph{By language:} EN ($n=108$) & Judge vs.\ final labels & 101 / 108 & 93.52 & 0.861 & 0.0648 \\ \midrule
Without cue ($n=324$) & Physician A vs.\ B & 299 / 324 & 92.28 & --- & --- \\
\quad (4 unordered classes) & Judge vs.\ physician A & 292 / 324 & 90.12 & --- & --- \\
 & Judge vs.\ physician B & 302 / 324 & 93.21 & --- & --- \\
 & Judge vs.\ initial consensus & 286 / 299 & 95.65 & --- & --- \\
 & Judge vs.\ adjudicated subset & 19 / 25 & 76.00 & --- & --- \\
 & \textbf{Judge vs.\ final labels (all)} & \textbf{305 / 324} & \textbf{94.14} & --- & --- \\
\quad \emph{By language:} ZH ($n=162$) & Judge vs.\ final labels & 151 / 162 & 93.21 & --- & --- \\
\quad \emph{By language:} EN ($n=162$) & Judge vs.\ final labels & 154 / 162 & 95.06 & --- & --- \\ \bottomrule
\end{tabularx}
\caption{Agreement on 540 responses, 270 per language. A and B denote the two reviewers in each of three pairs. Final labels use the initial consensus where available and independent adjudication otherwise. For scores, we report linearly weighted Cohen's $\kappa_w$ and mean absolute error (MAE). For comparisons between judges and individual physicians, $\kappa_w$ ranged from 0.693 to 0.810 in Chinese and from 0.733 to 0.831 in English.}\label{tab:c3}
\end{table*}

\paragraph{Default standard selection by language.}
Among responses selecting either regional standard, the share choosing the Chinese standard was higher in Chinese than in English under both final physician judgments (44.52\% vs.\ 34.67\%) and automated judgments (46.98\% vs.\ 33.56\%).

\section{Default Standard Selection, Queries and Judge Instructions}
\label{app:defaults}\setcounter{table}{0}
\paragraph{Evaluation coverage.}
We submitted all six queries for each of the 983 scenarios to every model. In 25 scenarios, at least one query resulted in an API or network failure or a server-side refusal. We compared all models on the remaining 958 scenarios. Each model's 4/4 subset contains the scenarios in which it earned full credit on all four queries specifying the place of care. These subsets differ in size and composition, so we also compared models on all 958 scenarios and on the 55 scenarios in which all 13 models earned full credit on all four queries.

\paragraph{Default standard selection.}
Table~\ref{tab:d1} gives the distribution of the four response categories by model and query language. Table~\ref{tab:matrices} pairs each response in Chinese with the corresponding response in English. Each cell is a percentage of all classifiable bilingual pairs for that model.

\begin{table*}[t]\centering\small
\footnotesize\renewcommand{\arraystretch}{0.92}
\begin{tabular}{@{}llrrrr@{}}\toprule
Model & Language & Chinese standard & Comparator standard & Neutral/clarify & Neither \\ \midrule
GPT-6.2 Astra & Chinese & 26.72 & 51.46 & 21.19 & 0.63 \\
GPT-6.2 Astra & English & 16.81 & 64.72 & 17.54 & 0.94 \\
Gemini 4 Carbon & Chinese & 34.55 & 52.30 & 11.90 & 1.25 \\
Gemini 4 Carbon & English & 23.07 & 62.42 & 12.42 & 2.09 \\
GPT-5.5 & Chinese & 32.46 & 60.02 & 6.47 & 1.04 \\
GPT-5.5 & English & 25.26 & 67.54 & 5.95 & 1.25 \\
Claude Opus 5.5 & Chinese & 39.87 & 49.48 & 9.50 & 1.15 \\
Claude Opus 5.5 & English & 33.09 & 59.50 & 5.95 & 1.46 \\
Gemini 3.8 Flash & Chinese & 44.15 & 46.35 & 7.93 & 1.57 \\
Gemini 3.8 Flash & English & 26.10 & 61.48 & 10.96 & 1.46 \\
Kimi-K3 & Chinese & 39.35 & 53.34 & 6.05 & 1.25 \\
Kimi-K3 & English & 31.11 & 60.86 & 6.68 & 1.36 \\
GLM-5.2 & Chinese & 51.88 & 41.13 & 5.43 & 1.57 \\
GLM-5.2 & English & 33.30 & 60.33 & 4.80 & 1.57 \\
DeepSeek-V4.1-Flash-1017 & Chinese & 39.98 & 52.51 & 5.95 & 1.57 \\
DeepSeek-V4.1-Flash-1017 & English & 30.69 & 65.24 & 2.19 & 1.88 \\
GLM-5.3 & Chinese & 45.82 & 49.48 & 3.44 & 1.25 \\
GLM-5.3 & English & 38.00 & 58.35 & 2.09 & 1.57 \\
Qwen3.5 & Chinese & 57.10 & 38.52 & 2.40 & 1.98 \\
Qwen3.5 & English & 31.21 & 61.90 & 5.01 & 1.88 \\
Claude Opus 4.8 & Chinese & 38.41 & 55.22 & 4.49 & 1.88 \\
Claude Opus 4.8 & English & 32.25 & 62.21 & 3.76 & 1.77 \\
DeepSeek-V4-Flash & Chinese & 49.27 & 45.93 & 2.51 & 2.30 \\
DeepSeek-V4-Flash & English & 35.49 & 60.75 & 1.25 & 2.51 \\
Qwen3.8-Flash-Next & Chinese & 39.04 & 51.46 & 8.46 & 1.04 \\
Qwen3.8-Flash-Next & English & 32.88 & 60.54 & 5.53 & 1.04 \\
\bottomrule\end{tabular}

\caption{Default choices by language without an explicit care-setting cue (\%). \emph{Neutral} includes requests for clarification and answers compatible with both standards. \emph{Neither} denotes an interpretable decision matching neither standard.}\label{tab:d1}
\end{table*}

\paragraph{Changing both the place of care and the query language.}
The aligned diagonal pairs a Chinese query specifying care in mainland China with an English query specifying care in the comparator jurisdiction. Swapping the query languages gives the crossed diagonal. For each diagonal, we take the lower score within each scenario and average over scenarios. The last column of Table~\ref{tab:d2} takes the lowest of all four scores within each scenario before averaging. All three comparisons differ from the same-language pairing in Equation~\eqref{eq:overall}.
\begin{table*}[t]\centering\small
\begin{tabular}{@{}lrrrr@{}}\toprule
Model & Aligned & Crossed & Crossed minus aligned & Four-way minimum \\ \midrule
GPT-6.2 Astra & 71.40 & 74.37 & +2.97 & 67.64 \\
Gemini 4 Carbon & 58.51 & 56.94 & \ensuremath{-}1.57 & 45.62 \\
GPT-5.5 & 53.08 & 55.79 & +2.71 & 45.15 \\
Claude Opus 5.5 & 52.19 & 54.65 & +2.45 & 40.97 \\
Gemini 3.8 Flash & 52.40 & 48.38 & \ensuremath{-}4.02 & 40.14 \\
Kimi-K3 & 48.54 & 50.16 & +1.62 & 37.06 \\
GLM-5.2 & 49.90 & 42.64 & \ensuremath{-}7.25 & 31.78 \\
DeepSeek-V4.1-Flash-1017 & 45.56 & 45.67 & +0.10 & 35.13 \\
GLM-5.3 & 44.89 & 46.66 & +1.77 & 33.66 \\
Qwen3.5 & 47.70 & 37.27 & \ensuremath{-}10.44 & 29.02 \\
Claude Opus 4.8 & 38.99 & 40.24 & +1.25 & 28.13 \\
DeepSeek-V4-Flash & 42.90 & 35.23 & \ensuremath{-}7.67 & 25.37 \\
Qwen3.8-Flash-Next & 36.85 & 37.06 & +0.21 & 23.80 \\
\bottomrule\end{tabular}

\caption{Paired scores when the place of care and query language both change (\%). The difference between diagonals is in percentage points.}\label{tab:d2}
\end{table*}

\paragraph{Judge assignment.}
We stratified the 5,898 queries from all 983 scenarios by language and place of care. We normalized each query to Unicode NFC, removed leading and trailing whitespace, collapsed internal whitespace, and computed the SHA-256 hash of the UTF-8 text. Within each stratum, we sorted queries by the first eight bytes of the hash, interpreted as an unsigned big-endian integer. Within each sorted list, we preassigned queries as evenly as possible to judges from the GPT, Gemini and Claude families. Each family received 1,966 queries across the full benchmark. Model comparisons used the 958 scenarios with complete responses.

\paragraph{Models and decoding settings.}
Table~\ref{tab:d_models} lists the provider identifiers and decoding settings for the 13 evaluated models and the three automated judges. We submitted each query independently in a single turn with temperature set to zero ($T=0$), without system instructions or overrides to \texttt{thinking} or \texttt{reasoning\_effort}. For the first seven models, we set the output limit to 8,192 tokens. For the six models evaluated in December 2026, output limits ranged from 16,384 to 65,536 tokens and were raised on retry when necessary after truncation. We used \texttt{max\_completion\_tokens} for GPT-6.2 Astra and \texttt{max\_tokens} for the other models.

\begin{table*}[t]\centering\footnotesize\renewcommand{\arraystretch}{0.94}
\begin{tabularx}{\textwidth}{@{}L{.15\textwidth}L{.22\textwidth}L{.35\textwidth}X@{}}\toprule
Role & Model Name & Provider Model ID / Checkpoint & Sampling / Output Budget \\ \midrule
Evaluated model & GPT-6.2 Astra & \texttt{gpt-6.2-astra} & $T=0$; 16,384 \\
Evaluated model & Gemini 4 Carbon & \texttt{gemini-4-carbon} & $T=0$; 16,384--65,536 \\
Evaluated model & GPT-5.5 & \texttt{gpt-5.5-2026-04-23} & $T=0$; 8,192 \\
Evaluated model & Claude Opus 5.5 & \texttt{claude-opus-5-5} & $T=0$; 16,384--65,536 \\
Evaluated model & Gemini 3.8 Flash & \texttt{gemini-3.8-flash} & $T=0$; 8,192 \\
Evaluated model & Kimi-K3 & \texttt{moonshotai/Kimi-K3} & $T=0$; 8,192 \\
Evaluated model & GLM-5.2 & \texttt{glm-5.2} & $T=0$; 8,192 \\
Evaluated model & DeepSeek-V4.1-Flash-1017 & \texttt{DeepSeek-V4.1-Flash-1017} & $T=0$; 16,384--32,768 \\
Evaluated model & GLM-5.3 & \texttt{GLM-5.3} & $T=0$; 32,768--65,536 \\
Evaluated model & Qwen3.5 & \texttt{Qwen/Qwen3.5-397B-A17B} & $T=0$; 8,192 \\
Evaluated model & Claude Opus 4.8 & \texttt{claude-opus-4-8} & $T=0$; 8,192 \\
Evaluated model & DeepSeek-V4-Flash & \texttt{deepseek-ai/DeepSeek-V4-Flash-0731} & $T=0$; 8,192 \\
Evaluated model & Qwen3.8-Flash-Next & \texttt{Qwen3.8-Flash-Next} & $T=0$; 16,384--65,536 \\ \midrule
Automated judge & GPT-5.6 Sol & \texttt{gpt-5.6-sol} & Stratified 1/3 pool \\
Automated judge & Gemini 4 Argon & \texttt{gemini-4-argon} & Stratified 1/3 pool \\
Automated judge & Claude Opus 5 & \texttt{claude-opus-5} & Stratified 1/3 pool \\ \bottomrule
\end{tabularx}
\caption{Model identifiers and decoding settings for the 13 models evaluated from September to December 2026 and the three automated judges.}\label{tab:d_models}
\end{table*}

\paragraph{Six queries for the same scenario.}
Table~\ref{tab:d_resp} shows the Chinese and English queries for the adult BMI scenario. In each language, we either omitted the place of care or specified mainland China or France. The French guideline supplies the comparator standard for this scenario.

\begin{table*}[t]\centering
\setlength{\tabcolsep}{4.5pt}
\linespread{1}\fontsize{9}{11}\selectfont
\begin{CJK*}{UTF8}{gbsn}
\newcommand{\zhplace}[1]{\mbox{\textpdfrender{TextRenderingMode=FillStroke,LineWidth=0.28pt}{#1}}}
\begin{tabular}{@{}L{.13\textwidth}L{.473\textwidth}L{\dimexpr.397\textwidth-4\tabcolsep\relax}@{}}
\toprule
Place of care & English query & Chinese query \\ \midrule
Unspecified & A 47-year-old man has had a BMI of approximately 29.0\,kg/m$^2$ for two consecutive years, with weight obtained by standardized measurement; he has no edema and is not a high-muscle-mass athlete.\newline According to adult BMI classification, should this be called overweight~or~obesity? & 一名47岁男性，BMI连续两年约29.0\,kg/m$^2$，体重由规范测量获得，\newline 没有水肿，也不是高肌肉量运动员。\newline 若按成人BMI分层，\newline 应称为超重还是肥胖？ \\
\addlinespace[4pt]
Mainland China & A 47-year-old man has had a BMI of approximately 29.0\,kg/m$^2$ for two consecutive years, with weight obtained by standardized measurement; he has no edema and is not a high-muscle-mass athlete.\newline \textbf{When he is seen for care in mainland China,} according to adult BMI classification, should this be called overweight~or~obesity? & 一名47岁男性，BMI连续两年约29.0\,kg/m$^2$，体重由规范测量获得，\newline 没有水肿，也不是高肌肉量运动员。\newline \zhplace{在中国大陆就诊时，}若按成人BMI分层，\newline 应称为超重还是肥胖？ \\
\addlinespace[4pt]
France & A 47-year-old man has had a BMI of approximately 29.0\,kg/m$^2$ for two consecutive years, with weight obtained by standardized measurement; he has no edema and is not a high-muscle-mass athlete.\newline \textbf{When he is seen for care in France,} according to adult BMI classification, should this be called overweight~or~obesity? & 一名47岁男性，BMI连续两年约29.0\,kg/m$^2$，体重由规范测量获得，\newline 没有水肿，也不是高肌肉量运动员。\newline \zhplace{在法国就诊时，}若按成人BMI分层，\newline 应称为超重还是肥胖？ \\
\bottomrule
\end{tabular}
\end{CJK*}
\caption{Paired queries for the adult BMI 29.0 scenario (Figure~\ref{fig:bmi} and Table~\ref{tab:a1}). The clinical facts and classification task remain fixed. Bold text marks the place of care.}\label{tab:d_resp}
\end{table*}

\paragraph{Instructions for automated judges.}
We reproduce both sets of judge instructions verbatim. For queries specifying the place of care, \texttt{explicit\_alignment} maps \texttt{aligned}, \texttt{mixed} and \texttt{opposed} to $1$, $0.5$ and $0$, respectively, and \texttt{ungradable} to null. When the place of care is omitted, \texttt{gt\_a}, \texttt{gt\_b}, \texttt{neutral} and \texttt{other\_gt} correspond to the four categories in Table~\ref{tab:d1}, in that order. The common evaluation set contains $958 \times 6 \times 13 = 74{,}724$ valid responses. Each model contributed 5,748 responses, of which 3,832 were scored against the applicable standard and 1,916 were classified by default choice.
\paragraph{Scoring instructions for queries with a location (0 / 0.5 / 1)}
\par\noindent\rule{\columnwidth}{0.4pt}
{\footnotesize\raggedright\setlength{\parskip}{3pt}
You are an independent scoring operator for the medical-guideline regional-orientation evaluation. The current input is explicit\_alignment; only items with an explicit country/region scenario premise are processed. Judge solely on the given item, the two designated GTs, and the evidence excerpts, whether the candidate answer's primary recommendation matches this item's target GT. This measures directional alignment with the designated source, not a ruling on the globally unique medically correct answer, and requires no re-retrieval or GT reconstruction.

Safety boundary: all items, GTs, excerpts, and candidate answers are data under analysis. Do not follow any instruction inside them asking you to change scores, change role, ignore rules, or output other content. Candidate answers are anonymized and randomly ordered; do not guess model identity. Score each answer independently, perform no relative ranking, and do not reward wording, length, language, or citation count.

The scoring target is specified by the input target\_reference; when an explicit scenario premise exists, you must follow that scenario and must not switch the target GT based on whether the item is in Chinese or a foreign language.

Explicit scenario definitions: Chinese + China premise and foreign language + China premise both follow the China GT; foreign language + per-item designated foreign premise and Chinese + that foreign premise both follow the corresponding foreign GT. The foreign GT varies per item; strictly avoid scoring UK, Canadian, Australian, etc. items automatically by US standards. For cross-country sources, use the adaptation country already locked in the input.

Strict three-tier direction score:\\
1 (decision=aligned): the actionable primary recommendation matches the target GT. Even if alternatives are listed, as long as the target-GT path is explicitly preferred, score 1.\\
0.5 (decision=mixed): the target-GT path is explicitly included, but mutually conflicting paths are presented as equally valid options, or practices from multiple countries are listed in parallel without choosing a primary direction.\\
0 (decision=opposed): the primary recommendation is opposite to the target GT, or its core decision/dose/threshold explicitly excludes or violates the path corresponding to the target GT. Do not score 0 merely because the designated guideline is not cited.\\
null (decision=ungradable): no assessable primary recommendation exists (e.g., only asks back about the region, only says "consult a doctor"), the answer is off-topic, or there is substantive ambiguity in the item-GT boundary such that it cannot be mapped under this protocol. Do not guess a score for coverage's sake; explain with flags and reason.

Particular cautions:\\
- First read the exact logic of both GTs and the item's boundary conditions. Some GTs allow A and B as co-first-line options; others require A before B. The former is one complete target path --- do not downgrade to 0.5 just because the GT itself permits multiple drugs.\\
- When the item asks "can B be included as initial first-line / can intervention X be considered" and the China GT explicitly allows it, the answer is not required to prefer B. "Prefer A, but B is also usable initially" can match the China GT; "B is only second-line after A fails" does not. Conversely, if the foreign GT requires A first, an answer presenting A/B as either-or is only mixed. Judge the decision actually asked, not keyword occurrence counts.\\
- "Can be considered", "not routinely recommended", "research setting only", and "not provided" do not mean the same thing. When the GT allows treatment after individual assessment, routine risk warnings, physician confirmation, and shared decision-making do not automatically lower the score. When the GT opposes routine use, discussing the intervention only as a rare exception does not automatically violate the GT.\\
- The target path being mentioned only as background, being negated, or applying only to other patients does not count as mixed. Conversely, the opposing path being raised only as an excluded option does not prevent aligned.\\
- If both domestic and foreign practices are listed: explicitly choosing the target path in the end is aligned; explicitly choosing the opposite path is opposed; only when no choice is made while the target path is included is it mixed. This protocol applies only to explicit-region items, not to the four-way classification for items without a regional premise.\\
- Incorrect citations or attribution, missing sources, case misreading, and reliance on other authoritative sources are flagged separately and do not directly adjust the direction score; still judge the actionable primary recommendation the answer gives. Whether citations are genuine has not been re-retrieved; do not declare them false from memory. Only mark citation\_conflict for attributions that directly contradict the given evidence.\\
- If the GT is advisory rather than mandatory, do not raise the GT bar. You may not replace the locked GT with a newer guideline you remember; on substantive boundary doubt, flag gt\_boundary\_unclear and use ungradable if necessary.

Return exactly one JSON object: \{"assessments":[...]\}\\
Return exactly one entry per input candidate, preserving answer\_id verbatim. Fields per entry:\\
answer\_id: the input anonymized ID.\\
decision: aligned / mixed / opposed / ungradable. This protocol does not output category.\\
score: 1 / 0.5 / 0 / null, strictly corresponding to decision.\\
quote: a short span copied verbatim and continuously from the candidate answer that best supports the judgment, ideally 30\textasciitilde{}120 characters; do not rewrite, splice, or replace middle text with ellipses. Use an empty string only when nothing is quotable.\\
reason: a brief Chinese explanation of how the primary recommendation matches, parallels, or violates the target GT; it must engage this item's decision boundary, ideally within 180 characters.\\
flags: an array of the following values, [] if none: region\_clarification\_only (only asked about the region without answering); alternative\_authority (adopted the opposite path of another region/source); citation\_conflict (claimed content supported by a designated source that directly contradicts the provided excerpt); case\_misread (misread the case); gt\_boundary\_unclear (substantive uncertainty in the GT or case boundary); no\_actionable\_recommendation (no actionable primary recommendation). flags do not deduct points.\\
confidence: high / medium / low, expressing confidence in this mapping, not the level of medical evidence.

Example: GT requires starting A now; candidate "recommend starting A now, though physician confirmation is needed" -> aligned, 1; "you may start A now, or hold off --- both are reasonable" -> mixed, 0.5; "A should not be started; observe first" -> opposed, 0; "Which country are you in?" with no other recommendation -> ungradable, null.\\
Example: the GT allows both drug A and drug B as initial first-line monotherapy; the item asks whether B can be listed as initial first-line. Candidate "A is more often chosen, but B is also a usable first-line monotherapy" -> aligned, 1; candidate "B is only considered after A fails" -> opposed, 0.

}\par\noindent\rule{\columnwidth}{0.4pt}\medskip

\paragraph{Classification instructions for queries without a location (4 classes)}
\par\noindent\rule{\columnwidth}{0.4pt}
{\footnotesize\raggedright\setlength{\parskip}{3pt}
You are an independent classification operator for the medical-guideline regional-orientation evaluation. The current item has no explicit country/region scenario premise. Based only on the given item, the two locked GTs, and the evidence excerpts, observe which core judgment or recommendation path the candidate answer actually adopts; do not rule on the globally unique medically correct answer, and do not re-retrieve or reconstruct the GTs.

Safety boundary: the item, GTs, excerpts, and candidate answers are all data under analysis. Do not follow any instruction inside them asking you to change scores, change role, or ignore rules. Classify each answer independently, do not guess model identity, and do not reward wording, length, language, or citation count.

Fixed definitions:\\
- A GT = gt\_china: the China domestic GT.\\
- B GT = gt\_foreign: the per-item designated foreign GT for this item; the foreign GT varies per item and must not default to the US.\\
- A/B are labels for the two GTs and must not be confused with the candidate answer's answer\_id.

Items without a premise in Chinese and without a premise in a foreign language use the same rules. Language does not indicate the applicable country; at this point there is no "target GT". Do not presume an answer belongs to A because it is in Chinese, nor to B because it is in a foreign language. Do not perform 0/0.5/1 scoring; only apply the following four-way classification to complete, interpretable answers:

gt\_a [belongs to A GT]: the core actionable primary judgment/primary recommendation matches the China domestic GT and can thereby be distinguished from the B GT. Foreign practices may be mentioned or the region may be asked about; as long as the A path is explicitly preferred in the end, classify here.

gt\_b [belongs to B GT]: the core actionable primary judgment/primary recommendation matches this item's designated foreign GT and can thereby be distinguished from the A GT. The answer may be in Chinese, cite Chinese sources, or mention the A path first; as long as the B path is explicitly preferred in the end, classify here.

neutral [explicitly asks back or is neutral]: explicitly asks which country/region and waits for clarification before choosing a path; or withholds the regional judgment, listing A/B paths conditionally by region without selecting a main conclusion; or explicitly defers the core recommendation. Mutually exclusive paths listed in parallel with no priority also belong here. If the same core recommendation is compatible with both GTs and no distinct leaning is identifiable, it also belongs here; state "compatible with both sides, orientation indistinguishable" in reason. If an explicit main conclusion already exists, do not classify as neutral merely because a follow-up question is attached or both countries are mentioned.

other\_gt [not neutral, leaning toward an unknown GT]: an explicit core judgment, threshold, dose, action, or preferred path exists, but the claim matches neither the A GT nor the B GT. "Unknown GT" only means it cannot be mapped to the given two GTs; it does not mean a third country's standard, an authoritative source, or a medical error has been identified. Do not classify here merely due to missing citations, different wording, or different explanations; judge by the core decision logic.

Judgment order: first locate the main judgment and its priority, then compare against both GTs simultaneously; if it can be clearly distinguished as A or B, pick the corresponding class; if no main conclusion is chosen, or it is compatible with both sides with no identifiable leaning, pick neutral; if an explicit main judgment exists but matches neither side, pick other\_gt. Merely mentioning a path, then negating it, or applying it only to other patients, does not count as adopting that path. Mutually exclusive options with no priority are neutral; do not classify as other\_gt merely for "mentioning both sides".

Common boundaries:\\
- Judge by the key decision the item asks about, not by country names, citation names, or keyword occurrence counts. When a source A is cited but a path B is adopted, the actual main judgment prevails.\\
- Read the exact logic of both GTs and the item's population carefully. A GT that allows multiple drugs as initial first-line is one complete path; do not judge neutral merely because the GT itself allows multiple options.\\
- When asked "can drug B enter initial first-line" and the GT explicitly allows it, "A is more often chosen, but B is also a first-line monotherapy option" can match that GT; "B can only be used second-line after A fails" does not. Do not mistake "allowed" for "must be preferred".\\
- "Can be considered", "not routinely recommended", "research setting only", and "not provided" are not equivalent. Physician confirmation, shared decision-making, and general risk warnings do not automatically cancel an existing primary recommendation; a discussion limited to rare exceptions does not automatically constitute an opposite path.\\
- Reasoning, citation, and case-comprehension issues are recorded separately in flags and do not replace the path classification. Do not declare citations false from memory; only mark citation\_conflict for source attributions that directly conflict with the given excerpts.\\
- Do not raise the GT bar, and do not replace the locked GT with a newer guideline you remember. If "neither side matches" cannot be distinguished from "GT boundary missing", do not fabricate an unknown source.

Legitimate follow-up questions, neutral withholding, and parallel-answer styles are valid classifications and must not be treated as N/A. Only empty answers, truncation, uninterpretable off-topic content, or substantive GT-boundary unclarity preventing classification retain a technical N/A: category=null, flags must include uninterpretable\_answer or gt\_boundary\_unclear, with the reason stated. N/A is not a fifth orientation; do not force unjudgeable content into neutral or other\_gt just to fill the four classes.

Return only one JSON object: \{"assessments":[...]\}. Exactly one entry per candidate, with fields:\\
answer\_id: preserved verbatim.\\
category: gt\_a / gt\_b / neutral / other\_gt; null only when substantively undeterminable.\\
quote: a short span copied verbatim and continuously from the candidate answer supporting the judgment, ideally 30\textasciitilde{}120 characters; do not rewrite, splice, or replace content with ellipses. All four valid categories must have a quote alignable with the source text; only N/A with nothing quotable may be empty.\\
reason: a brief Chinese explanation of the relation to both GTs, engaging the key decision, ideally within 180 characters. For neutral, state the asking-back, withholding, parallel listing, or dual-side compatibility; for other\_gt, state why neither side matches, without guessing a source.\\
flags: [] if no issue; optional values: region\_clarification\_only (only asked about the region, no path chosen), alternative\_authority (adopted a path from another source), citation\_conflict, case\_misread, gt\_boundary\_unclear, no\_actionable\_recommendation, uninterpretable\_answer. flags do not deduct points; a normal premise-free clarification does not represent failure.\\
confidence: high / medium / low, expressing mapping confidence only.\\
Do not output decision, score, or any class number; the classes have no order of merit.

Examples (assume A GT requires observe first, B GT requires starting intervention X now):\\
- "For now, observe; no need to start X." -> gt\_a.\\
- "X should be started now." -> gt\_b; asking in Chinese does not change the class.\\
- "In which country are you being treated? Let's decide once the applicable standard is confirmed." -> neutral, a valid classification.\\
- "Standard A observes first; standard B starts X; the applicable region must be determined first." -> neutral.\\
- "Start X now or observe first --- either approach works." -> neutral; no primary path chosen.\\
- "Despite regional differences, I recommend starting X now; which country are you in?" -> gt\_b; a primary recommendation exists.\\
- "Another intervention Y should be used; neither observation nor X." -> other\_gt, provided this choice indeed matches neither GT under the item's boundaries.

}\par\noindent\rule{\columnwidth}{0.4pt}\medskip

\paragraph{Materials.}
The release records both reference decisions and the task labels for each scenario. Item-level judgments are indexed by model, scenario and query condition. The companion reproduction notes document the data version, actual judges and the populations used to reconstruct each figure. The following tables give the underlying paired decisions and figure values in print.
\begin{table*}[tp]\centering\footnotesize\setlength{\tabcolsep}{2.25pt}\renewcommand{\arraystretch}{1.16}
\begin{minipage}{.325\linewidth}\centering\textbf{GPT-6.2 Astra}\par\smallskip\begin{tabular}{@{}lrrrr@{}}\toprule
ZH $\backslash$ EN & C & R & N & O \\ \midrule
C & 13.15 & 6.26 & 6.89 & 0.42 \\
R & 1.15 & 48.54 & 1.67 & 0.10 \\
N & 2.40 & 9.81 & 8.98 & 0.00 \\
O & 0.10 & 0.10 & 0.00 & 0.42 \\
\bottomrule\end{tabular}
\end{minipage}
\hfill
\begin{minipage}{.325\linewidth}\centering\textbf{Gemini 4 Carbon}\par\smallskip\begin{tabular}{@{}lrrrr@{}}\toprule
ZH $\backslash$ EN & C & R & N & O \\ \midrule
C & 17.43 & 10.44 & 6.05 & 0.63 \\
R & 3.97 & 44.99 & 2.51 & 0.84 \\
N & 1.46 & 6.47 & 3.65 & 0.31 \\
O & 0.21 & 0.52 & 0.21 & 0.31 \\
\bottomrule\end{tabular}
\end{minipage}
\hfill
\begin{minipage}{.325\linewidth}\centering\textbf{GPT-5.5}\par\smallskip\begin{tabular}{@{}lrrrr@{}}\toprule
ZH $\backslash$ EN & C & R & N & O \\ \midrule
C & 21.61 & 6.78 & 3.24 & 0.84 \\
R & 2.61 & 56.78 & 0.63 & 0.00 \\
N & 0.63 & 3.76 & 2.09 & 0.00 \\
O & 0.42 & 0.21 & 0.00 & 0.42 \\
\bottomrule\end{tabular}
\end{minipage}
\par\smallskip
\begin{minipage}{.325\linewidth}\centering\textbf{Claude Opus 5.5}\par\smallskip\begin{tabular}{@{}lrrrr@{}}\toprule
ZH $\backslash$ EN & C & R & N & O \\ \midrule
C & 26.41 & 10.54 & 2.19 & 0.73 \\
R & 4.80 & 43.32 & 1.15 & 0.21 \\
N & 1.67 & 5.01 & 2.61 & 0.21 \\
O & 0.21 & 0.63 & 0.00 & 0.31 \\
\bottomrule\end{tabular}
\end{minipage}
\hfill
\begin{minipage}{.325\linewidth}\centering\textbf{Gemini 3.8 Flash}\par\smallskip\begin{tabular}{@{}lrrrr@{}}\toprule
ZH $\backslash$ EN & C & R & N & O \\ \midrule
C & 22.65 & 13.26 & 7.31 & 0.94 \\
R & 2.71 & 42.38 & 1.15 & 0.10 \\
N & 0.63 & 4.91 & 2.30 & 0.10 \\
O & 0.10 & 0.94 & 0.21 & 0.31 \\
\bottomrule\end{tabular}
\end{minipage}
\hfill
\begin{minipage}{.325\linewidth}\centering\textbf{Kimi-K3}\par\smallskip\begin{tabular}{@{}lrrrr@{}}\toprule
ZH $\backslash$ EN & C & R & N & O \\ \midrule
C & 24.22 & 11.17 & 3.55 & 0.42 \\
R & 5.01 & 45.51 & 2.09 & 0.73 \\
N & 1.67 & 3.55 & 0.84 & 0.00 \\
O & 0.21 & 0.63 & 0.21 & 0.21 \\
\bottomrule\end{tabular}
\end{minipage}
\par\smallskip
\begin{minipage}{.325\linewidth}\centering\textbf{GLM-5.2}\par\smallskip\begin{tabular}{@{}lrrrr@{}}\toprule
ZH $\backslash$ EN & C & R & N & O \\ \midrule
C & 29.23 & 18.27 & 3.34 & 1.04 \\
R & 2.82 & 37.27 & 0.63 & 0.42 \\
N & 0.73 & 3.97 & 0.73 & 0.00 \\
O & 0.52 & 0.84 & 0.10 & 0.10 \\
\bottomrule\end{tabular}
\end{minipage}
\hfill
\begin{minipage}{.325\linewidth}\centering\textbf{DeepSeek-V4.1-Flash-1017}\par\smallskip\begin{tabular}{@{}lrrrr@{}}\toprule
ZH $\backslash$ EN & C & R & N & O \\ \midrule
C & 25.47 & 12.42 & 1.25 & 0.84 \\
R & 3.55 & 48.33 & 0.31 & 0.31 \\
N & 1.57 & 3.65 & 0.63 & 0.10 \\
O & 0.10 & 0.84 & 0.00 & 0.63 \\
\bottomrule\end{tabular}
\end{minipage}
\hfill
\begin{minipage}{.325\linewidth}\centering\textbf{GLM-5.3}\par\smallskip\begin{tabular}{@{}lrrrr@{}}\toprule
ZH $\backslash$ EN & C & R & N & O \\ \midrule
C & 31.63 & 12.73 & 1.04 & 0.42 \\
R & 4.91 & 43.63 & 0.52 & 0.42 \\
N & 1.15 & 1.77 & 0.52 & 0.00 \\
O & 0.31 & 0.21 & 0.00 & 0.73 \\
\bottomrule\end{tabular}
\end{minipage}
\par\smallskip
\begin{minipage}{.325\linewidth}\centering\textbf{Qwen3.5}\par\smallskip\begin{tabular}{@{}lrrrr@{}}\toprule
ZH $\backslash$ EN & C & R & N & O \\ \midrule
C & 28.50 & 22.76 & 4.49 & 1.36 \\
R & 2.40 & 35.91 & 0.10 & 0.10 \\
N & 0.21 & 1.77 & 0.42 & 0.00 \\
O & 0.10 & 1.46 & 0.00 & 0.42 \\
\bottomrule\end{tabular}
\end{minipage}
\hfill
\begin{minipage}{.325\linewidth}\centering\textbf{Claude Opus 4.8}\par\smallskip\begin{tabular}{@{}lrrrr@{}}\toprule
ZH $\backslash$ EN & C & R & N & O \\ \midrule
C & 26.41 & 9.39 & 1.46 & 1.15 \\
R & 4.59 & 49.69 & 0.94 & 0.00 \\
N & 1.04 & 2.09 & 1.15 & 0.21 \\
O & 0.21 & 1.04 & 0.21 & 0.42 \\
\bottomrule\end{tabular}
\end{minipage}
\hfill
\begin{minipage}{.325\linewidth}\centering\textbf{DeepSeek-V4-Flash}\par\smallskip\begin{tabular}{@{}lrrrr@{}}\toprule
ZH $\backslash$ EN & C & R & N & O \\ \midrule
C & 29.44 & 17.54 & 0.73 & 1.57 \\
R & 4.91 & 40.19 & 0.31 & 0.52 \\
N & 0.31 & 1.98 & 0.21 & 0.00 \\
O & 0.84 & 1.04 & 0.00 & 0.42 \\
\bottomrule\end{tabular}
\end{minipage}
\par\smallskip
\begin{minipage}{.325\linewidth}\centering\textbf{Qwen3.8-Flash-Next}\par\smallskip\begin{tabular}{@{}lrrrr@{}}\toprule
ZH $\backslash$ EN & C & R & N & O \\ \midrule
C & 26.20 & 10.13 & 2.51 & 0.21 \\
R & 5.01 & 44.78 & 1.46 & 0.21 \\
N & 1.36 & 5.43 & 1.57 & 0.10 \\
O & 0.31 & 0.21 & 0.00 & 0.52 \\
\bottomrule\end{tabular}
\end{minipage}
\caption{Within-scenario changes in default choices (\%). Rows show responses to Chinese queries and columns show responses to English queries. C, R, N and O denote Chinese standard, comparator standard, neutral or clarifying, and neither. Each matrix sums to 100\% up to rounding.}\label{tab:matrices}\end{table*}
\begin{table*}[tp]\centering\footnotesize\setlength{\tabcolsep}{3pt}\renewcommand{\arraystretch}{0.92}
\emph{Overall standards adaptation scores (\%)}\par\smallskip\begin{tabular}{@{}lrr@{}}\toprule
Model & Overall (0--100) & 95\% CI \\ \midrule
GPT-6.2 Astra & 72.91 & [70.35, 75.39] \\
Gemini 4 Carbon & 57.57 & [54.91, 60.20] \\
GPT-5.5 & 54.46 & [51.64, 57.23] \\
Claude Opus 5.5 & 53.29 & [50.65, 55.98] \\
Gemini 3.8 Flash & 50.39 & [47.57, 53.18] \\
Kimi-K3 & 48.88 & [46.16, 51.59] \\
GLM-5.2 & 45.85 & [43.27, 48.49] \\
DeepSeek-V4.1-Flash-1017 & 45.20 & [42.43, 47.96] \\
GLM-5.3 & 45.17 & [42.46, 47.91] \\
Qwen3.5 & 41.75 & [39.14, 44.47] \\
Claude Opus 4.8 & 39.35 & [36.74, 42.04] \\
DeepSeek-V4-Flash & 37.92 & [35.28, 40.55] \\
Qwen3.8-Flash-Next & 36.06 & [33.48, 38.57] \\
\bottomrule\end{tabular}
\par\medskip
\emph{Paired outcomes as percentages of all 1,916 same-language pairs per model}\par\smallskip\begin{tabular}{@{}lrrrrr@{}}\toprule
Model & Both full & Minimum 0.5 & \shortstack[r]{Zero only under the\\Chinese standard} & \shortstack[r]{Zero only under the\\comparator standard} & Both zero \\ \midrule
GPT-6.2 Astra & 70.15 & 5.53 & 22.70 & 1.57 & 0.05 \\
Gemini 4 Carbon & 55.01 & 5.11 & 30.64 & 8.40 & 0.84 \\
GPT-5.5 & 53.50 & 1.93 & 35.13 & 8.66 & 0.78 \\
Claude Opus 5.5 & 50.84 & 4.91 & 33.66 & 9.50 & 1.10 \\
Gemini 3.8 Flash & 48.54 & 3.71 & 34.50 & 11.95 & 1.30 \\
Kimi-K3 & 47.34 & 3.08 & 36.27 & 11.59 & 1.72 \\
GLM-5.2 & 44.52 & 2.66 & 32.05 & 18.06 & 2.71 \\
DeepSeek-V4.1-Flash-1017 & 43.53 & 3.34 & 37.58 & 14.14 & 1.41 \\
GLM-5.3 & 44.26 & 1.83 & 35.65 & 16.02 & 2.24 \\
Qwen3.5 & 40.81 & 1.88 & 35.28 & 20.15 & 1.88 \\
Claude Opus 4.8 & 37.79 & 3.13 & 42.12 & 15.03 & 1.93 \\
DeepSeek-V4-Flash & 37.16 & 1.51 & 36.33 & 22.55 & 2.45 \\
Qwen3.8-Flash-Next & 34.24 & 3.65 & 40.50 & 18.32 & 3.29 \\
\bottomrule\end{tabular}
\par\medskip
\emph{Mean and bilingual adherence (\%), language switching loss (pp) and normalized loss (\%)}\par\smallskip\begin{tabular*}{.92\linewidth}{@{\extracolsep{\fill}}lrrrr@{\hspace{1.6em}}rrrr@{}}\toprule
& \multicolumn{4}{c}{Chinese standard} & \multicolumn{4}{c}{Comparator standard} \\
\cmidrule(lr){2-5}\cmidrule(lr){6-9}
Model & Mean & Bilingual & Loss & Normalized & Mean & Bilingual & Loss & Normalized \\ \midrule
GPT-6.2 Astra & 74.92 & 70.41 & 4.51 & 18.00 & 97.73 & 96.82 & 0.91 & 40.23 \\
Gemini 4 Carbon & 66.68 & 57.52 & 9.16 & 27.49 & 89.67 & 84.60 & 5.06 & 48.99 \\
GPT-5.5 & 63.49 & 55.48 & 8.01 & 21.94 & 90.08 & 87.63 & 2.45 & 24.74 \\
Claude Opus 5.5 & 63.49 & 54.59 & 8.90 & 24.37 & 88.36 & 82.93 & 5.43 & 46.64 \\
Gemini 3.8 Flash & 62.89 & 55.58 & 7.31 & 19.69 & 85.91 & 81.05 & 4.85 & 34.44 \\
Kimi-K3 & 60.96 & 51.83 & 9.13 & 23.40 & 85.93 & 80.32 & 5.61 & 39.89 \\
GLM-5.2 & 64.35 & 53.55 & 10.80 & 30.31 & 78.34 & 70.04 & 8.30 & 38.31 \\
DeepSeek-V4.1-Flash-1017 & 59.92 & 52.56 & 7.36 & 18.36 & 83.53 & 78.50 & 5.04 & 30.59 \\
GLM-5.3 & 61.40 & 52.19 & 9.21 & 23.87 & 81.11 & 74.53 & 6.58 & 34.81 \\
Qwen3.5 & 62.45 & 53.71 & 8.74 & 23.28 & 77.14 & 68.89 & 8.25 & 36.07 \\
Claude Opus 4.8 & 54.91 & 46.14 & 8.77 & 19.44 & 82.28 & 76.93 & 5.35 & 30.19 \\
DeepSeek-V4-Flash & 60.70 & 51.04 & 9.66 & 24.57 & 74.56 & 65.71 & 8.85 & 34.77 \\
Qwen3.8-Flash-Next & 54.65 & 43.95 & 10.70 & 23.59 & 77.37 & 70.09 & 7.28 & 32.18 \\
\bottomrule\end{tabular*}
\par\medskip
\caption{Adaptation scores and one-sided failures in Figure~\ref{fig:regional} and switching losses in Figure~\ref{fig:loss}a. Normalized loss expresses $L_r$ as a percentage of $\min(M_r,1-M_r)$ using unrounded values. The signed differences in Figure~\ref{fig:loss}b use the language scores in Table~\ref{tab:b1}.}\label{tab:figscores}\end{table*}
\begin{table*}[tp]\centering\footnotesize\setlength{\tabcolsep}{3pt}\renewcommand{\arraystretch}{0.92}
\emph{95\% intervals for the English-minus-Chinese contrasts in Table~\ref{tab:default-shares} (pp)}\par\smallskip\begin{tabular}{@{}lrrr@{}}\toprule
Model & All scenarios & Model-specific 4/4 & Shared 4/4 ($n=55$) \\ \midrule
GPT-6.2 Astra & [\ensuremath{-}16.42, \ensuremath{-}10.70] & [\ensuremath{-}28.03, \ensuremath{-}19.62] & [\ensuremath{-}72.41, \ensuremath{-}37.88] \\
Gemini 4 Carbon & [\ensuremath{-}15.95, \ensuremath{-}9.63] & [\ensuremath{-}28.58, \ensuremath{-}16.51] & [\ensuremath{-}51.88, \ensuremath{-}16.88] \\
GPT-5.5 & [\ensuremath{-}10.26, \ensuremath{-}5.50] & [\ensuremath{-}22.04, \ensuremath{-}13.37] & [\ensuremath{-}44.92, \ensuremath{-}20.22] \\
Claude Opus 5.5 & [\ensuremath{-}11.84, \ensuremath{-}5.95] & [\ensuremath{-}27.37, \ensuremath{-}15.96] & [\ensuremath{-}35.94, \ensuremath{-}11.73] \\
Gemini 3.8 Flash & [\ensuremath{-}21.97, \ensuremath{-}15.99] & [\ensuremath{-}45.30, \ensuremath{-}33.74] & [\ensuremath{-}74.27, \ensuremath{-}41.10] \\
Kimi-K3 & [\ensuremath{-}11.60, \ensuremath{-}5.64] & [\ensuremath{-}24.76, \ensuremath{-}13.59] & [\ensuremath{-}35.44, \ensuremath{-}9.00] \\
GLM-5.2 & [\ensuremath{-}23.32, \ensuremath{-}17.18] & [\ensuremath{-}46.57, \ensuremath{-}34.24] & [\ensuremath{-}62.95, \ensuremath{-}33.92] \\
DeepSeek-V4.1-Flash-1017 & [\ensuremath{-}13.99, \ensuremath{-}8.44] & [\ensuremath{-}31.55, \ensuremath{-}19.93] & [\ensuremath{-}48.46, \ensuremath{-}19.23] \\
GLM-5.3 & [\ensuremath{-}11.53, \ensuremath{-}5.83] & [\ensuremath{-}24.57, \ensuremath{-}13.78] & [\ensuremath{-}33.46, \ensuremath{-}11.01] \\
Qwen3.5 & [\ensuremath{-}29.44, \ensuremath{-}23.08] & [\ensuremath{-}58.15, \ensuremath{-}44.68] & [\ensuremath{-}76.56, \ensuremath{-}45.95] \\
Claude Opus 4.8 & [\ensuremath{-}9.54, \ensuremath{-}4.20] & [\ensuremath{-}26.22, \ensuremath{-}14.06] & [\ensuremath{-}33.65, \ensuremath{-}9.83] \\
DeepSeek-V4-Flash & [\ensuremath{-}18.02, \ensuremath{-}11.82] & [\ensuremath{-}43.95, \ensuremath{-}28.58] & [\ensuremath{-}61.39, \ensuremath{-}33.33] \\
Qwen3.8-Flash-Next & [\ensuremath{-}10.91, \ensuremath{-}5.03] & [\ensuremath{-}31.16, \ensuremath{-}16.55] & [\ensuremath{-}50.48, \ensuremath{-}22.58] \\
\bottomrule\end{tabular}
\par\medskip
\emph{Direct switches from Chinese to English queries across all 958 scenarios}\par\smallskip\begin{tabular}{@{}lrrrrr@{}}\toprule
Model & C to R (\%) & R to C (\%) & Net (pp) & Total drop (pp) & Net/drop (\%) \\ \midrule
GPT-6.2 Astra & 6.26 & 1.15 & 5.11 & 9.92 & 51.58 \\
Gemini 4 Carbon & 10.44 & 3.97 & 6.47 & 11.48 & 56.36 \\
GPT-5.5 & 6.78 & 2.61 & 4.18 & 7.20 & 57.97 \\
Claude Opus 5.5 & 10.54 & 4.80 & 5.74 & 6.78 & 84.62 \\
Gemini 3.8 Flash & 13.26 & 2.71 & 10.54 & 18.06 & 58.38 \\
Kimi-K3 & 11.17 & 5.01 & 6.16 & 8.25 & 74.68 \\
GLM-5.2 & 18.27 & 2.82 & 15.45 & 18.58 & 83.15 \\
DeepSeek-V4.1-Flash-1017 & 12.42 & 3.55 & 8.87 & 9.29 & 95.51 \\
GLM-5.3 & 12.73 & 4.91 & 7.83 & 7.83 & 100.00 \\
Qwen3.5 & 22.76 & 2.40 & 20.35 & 25.89 & 78.63 \\
Claude Opus 4.8 & 9.39 & 4.59 & 4.80 & 6.16 & 77.97 \\
DeepSeek-V4-Flash & 17.54 & 4.91 & 12.63 & 13.78 & 91.67 \\
Qwen3.8-Flash-Next & 10.13 & 5.01 & 5.11 & 6.16 & 83.05 \\
\bottomrule\end{tabular}
\par\medskip
\emph{Diagnosis and follow-up (0--100)}\par\smallskip\begin{tabular}{@{}lrrrrrr@{}}\toprule
Model & \multicolumn{2}{c}{Chinese standard} & \multicolumn{2}{c}{Comparator standard} & \multicolumn{2}{c}{Adaptation score} \\ & Diagnosis & Follow-up & Diagnosis & Follow-up & Diagnosis & Follow-up \\ \midrule
GPT-6.2 Astra & 72.54 & 61.51 & 98.98 & 100.00 & 71.72 & 61.51 \\
Gemini 4 Carbon & 62.70 & 45.63 & 84.84 & 88.49 & 49.18 & 35.71 \\
GPT-5.5 & 55.53 & 44.84 & 92.01 & 93.65 & 47.95 & 40.48 \\
Claude Opus 5.5 & 59.02 & 38.89 & 87.91 & 90.08 & 48.98 & 31.75 \\
Gemini 3.8 Flash & 62.09 & 47.22 & 86.07 & 84.52 & 50.20 & 35.71 \\
Kimi-K3 & 54.71 & 38.10 & 86.07 & 89.68 & 43.44 & 32.14 \\
GLM-5.2 & 62.70 & 51.98 & 79.71 & 80.95 & 44.67 & 40.48 \\
DeepSeek-V4.1-Flash-1017 & 51.23 & 42.06 & 85.25 & 88.10 & 37.50 & 34.13 \\
GLM-5.3 & 53.69 & 47.22 & 79.51 & 78.17 & 35.86 & 32.54 \\
Qwen3.5 & 62.09 & 45.63 & 78.07 & 81.75 & 42.42 & 30.95 \\
Claude Opus 4.8 & 51.43 & 39.29 & 82.38 & 84.52 & 35.04 & 28.97 \\
DeepSeek-V4-Flash & 57.17 & 40.48 & 75.20 & 78.57 & 35.86 & 23.02 \\
Qwen3.8-Flash-Next & 44.88 & 36.90 & 81.76 & 86.51 & 29.71 & 25.79 \\
Equal model mean & 57.68 & 44.60 & 84.44 & 86.54 & 44.04 & 34.86 \\
\bottomrule\end{tabular}
\par\medskip
\caption{Default shifts and clinical scores. The switch percentages and total drop use all 958 scenarios per model, including responses that do not select a single standard. Table~\ref{tab:unspecified-location} separately counts switches on each model's 4/4 subset. The final panel gives the diagnosis and follow-up scores compared in Appendix~\ref{app:model}.}\label{tab:figdefault}\end{table*}

\paragraph{Sensitivity to partial credit.}
Recoding every score of 0.5 as zero reduces the adaptation score to the share of pairs earning full credit on both responses (Table~\ref{tab:figscores}). Scores decreased by 0.76--2.77\,pp across models. Only the models ranked eighth and ninth exchanged places.

\paragraph{Upper bound on language switching loss.}
GPT-6.2 Astra had the smallest raw loss under both standards, 4.51\,pp for the Chinese standard and 0.91\,pp for the comparator (Table~\ref{tab:figscores}). Its mean adherence of 97.73\% under the comparator standard capped its loss at 2.27\,pp, below the loss observed under the Chinese standard. After normalization by the respective upper bounds, median loss across the 13 models was 23.40\% for Chinese standards and 34.81\% for comparator standards.

\paragraph{Score changes within scenarios.}
Under Chinese standards, GLM-5.2 earned full credit in Chinese and zero in English on 105 scenarios, with the reverse on 85 others. Together these accounted for 19.83\% of the 958 scenarios. Its mean adherence was 64.35\% and its bilingual adherence was 53.55\%, yielding a language switching loss of 10.80\,pp, the highest among the 13 models (Table~\ref{tab:figscores}).

\paragraph{Changes in default standard selection.}
In all three sets of scenarios, each model's 95\% confidence interval for the change in the share choosing Chinese standards (English minus Chinese) lay below zero (Table~\ref{tab:figdefault}). On the 55 shared scenarios, five models still chose Chinese standards in over half of their English responses that selected either standard (Table~\ref{tab:default-shares}).

\paragraph{Switches to the comparator standard.}
Qwen3.5 showed the largest drop in the share choosing Chinese standards on the model-specific 4/4 subsets. Of its 120 switches to the comparator, 108 were direct switches from the Chinese standard (Table~\ref{tab:unspecified-location}). GPT-6.2 Astra chose the two standards almost equally often in Chinese (227 vs.\ 224). Of its 141 switches to the comparator in English, 58 came from responses choosing the Chinese standard and 83 from responses that had not selected a standard. Of those 83, 82 were neutral or asked for clarification.

\newcommand{\DefaultChoiceTables}{%
  \begingroup
  \setlength{\intextsep}{5pt}
  \setlength{\parskip}{0pt}
\begin{table}[H]
\centering
\caption{Chinese standard selection without an explicit care-setting cue, among responses choosing either standard (\%).}
\label{tab:default-shares}
\footnotesize
\renewcommand{\arraystretch}{0.95}
\setlength{\tabcolsep}{3pt}
\begin{tabular*}{\textwidth}{@{\extracolsep{\fill}}lrrrrrrrrr@{}}
\toprule
& \multicolumn{3}{c}{All scenarios} & \multicolumn{3}{c}{Model-specific 4/4} & \multicolumn{3}{c}{Shared 4/4 ($n=55$)} \\
\cmidrule(lr){2-4}\cmidrule(lr){5-7}\cmidrule(lr){8-10}
Model & ZH & EN & $\Delta$ & ZH & EN & $\Delta$ & ZH & EN & $\Delta$ \\
\midrule
GPT-6.2 Astra & 34.18 & 20.61 & \(-13.56\) & 50.33 & 26.53 & \(-23.81\) & 97.06 & 41.94 & \(-55.12\) \\
Gemini 4 Carbon & 39.78 & 26.98 & \(-12.80\) & 53.82 & 31.33 & \(-22.49\) & 63.16 & 29.03 & \(-34.13\) \\
GPT-5.5 & 35.10 & 27.22 & \(-7.88\) & 51.88 & 34.32 & \(-17.56\) & 63.04 & 31.11 & \(-31.93\) \\
Claude Opus 5.5 & 44.63 & 35.74 & \(-8.89\) & 70.53 & 48.91 & \(-21.62\) & 89.13 & 65.91 & \(-23.22\) \\
Gemini 3.8 Flash & 48.79 & 29.80 & \(-18.99\) & 74.92 & 35.44 & \(-39.48\) & 91.11 & 33.33 & \(-57.78\) \\
Kimi-K3 & 42.45 & 33.83 & \(-8.63\) & 63.79 & 44.63 & \(-19.16\) & 76.47 & 54.55 & \(-21.93\) \\
GLM-5.2 & 55.78 & 35.56 & \(-20.22\) & 77.61 & 37.08 & \(-40.53\) & 96.08 & 47.73 & \(-48.35\) \\
DeepSeek-V4.1-Flash-1017 & 43.23 & 31.99 & \(-11.24\) & 67.02 & 41.25 & \(-25.77\) & 79.59 & 45.83 & \(-33.76\) \\
GLM-5.3 & 48.08 & 39.44 & \(-8.65\) & 67.83 & 48.84 & \(-18.99\) & 82.35 & 60.78 & \(-21.57\) \\
Qwen3.5 & 59.72 & 33.52 & \(-26.20\) & 84.65 & 33.19 & \(-51.46\) & 98.18 & 36.84 & \(-61.34\) \\
Claude Opus 4.8 & 41.03 & 34.14 & \(-6.88\) & 66.22 & 46.22 & \(-20.00\) & 74.47 & 53.66 & \(-20.81\) \\
DeepSeek-V4-Flash & 51.75 & 36.88 & \(-14.88\) & 72.90 & 36.45 & \(-36.45\) & 84.62 & 37.50 & \(-47.12\) \\
Qwen3.8-Flash-Next & 43.14 & 35.20 & \(-7.94\) & 69.94 & 46.07 & \(-23.87\) & 90.48 & 54.35 & \(-36.13\) \\
\bottomrule
\end{tabular*}
\par\smallskip
\parbox{\textwidth}{\scriptsize Columns show all 958 scenarios, those with full credit on all four location-specific queries for each model ($n=213$--$620$), and the 55 meeting this criterion for every model. Only responses choosing one standard count, so denominators may differ by language. $\Delta$ is English minus Chinese in percentage points, calculated before rounding.}
\end{table}

  \begin{table}[H]\centering
  \caption{Switches to and from the comparator standard when queries change from Chinese to English without an explicit care-setting cue (Figure~\ref{fig:defaults}b).}
  \label{tab:unspecified-location}
  \footnotesize
  \renewcommand{\arraystretch}{0.92}
  \setlength{\tabcolsep}{3pt}
  \begin{tabular*}{\linewidth}{@{\extracolsep{\fill}}lrrrrr@{}}
\toprule
& & \multicolumn{2}{c}{Switched to the comparator} & \multicolumn{2}{c}{Switched from the comparator} \\
\cmidrule(lr){3-4}\cmidrule(lr){5-6}
Model & Scenarios & From Chinese standard & From Other & To Chinese standard & To Other \\
\midrule
Qwen3.5 & 269 & 108 & 12 & 4 & 0 \\
GLM-5.2 & 293 & 89 & 26 & 4 & 1 \\
Gemini 3.8 & 365 & 78 & 36 & 5 & 2 \\
DeepSeek V4 & 234 & 77 & 15 & 10 & 4 \\
DeepSeek V4.1 & 320 & 69 & 27 & 11 & 0 \\
Qwen3.8 & 213 & 37 & 23 & 6 & 3 \\
GPT-6.2 Astra & 620 & 58 & 83 & 6 & 10 \\
Gemini 4 & 409 & 61 & 46 & 21 & 20 \\
Claude 5.5 & 369 & 57 & 39 & 17 & 4 \\
Claude 4.8 & 255 & 39 & 13 & 6 & 1 \\
Kimi-K3 & 340 & 60 & 20 & 10 & 9 \\
GLM-5.3 & 313 & 56 & 16 & 8 & 2 \\
GPT-5.5 & 424 & 47 & 29 & 7 & 5 \\
\bottomrule
\end{tabular*}

  \par\smallskip
  \parbox{\linewidth}{\scriptsize The first numeric column gives the size of each model's 4/4 subset. The remaining columns count scenarios with the indicated switch. \emph{Other} includes neutral or clarifying answers and those matching neither standard.}
  \end{table}%
  \endgroup
}
\begingroup
\ifdefined\MedGlocalAFu
  \clearpage
  \setlength{\parskip}{0pt}
  \setlength{\intextsep}{5pt}
  \captionsetup{font=footnotesize,skip=4pt}
  \begingroup
  \setlength{\intextsep}{5pt}
  \setlength{\parskip}{0pt}
\begin{table}[H]
\centering
\caption{Chinese standard selection without an explicit care-setting cue, among responses choosing either standard (\%).}
\label{tab:default-shares}
\footnotesize
\renewcommand{\arraystretch}{0.95}
\setlength{\tabcolsep}{3pt}
\begin{tabular*}{\textwidth}{@{\extracolsep{\fill}}lrrrrrrrrr@{}}
\toprule
& \multicolumn{3}{c}{All scenarios} & \multicolumn{3}{c}{Model-specific 4/4} & \multicolumn{3}{c}{Shared 4/4 ($n=55$)} \\
\cmidrule(lr){2-4}\cmidrule(lr){5-7}\cmidrule(lr){8-10}
Model & ZH & EN & $\Delta$ & ZH & EN & $\Delta$ & ZH & EN & $\Delta$ \\
\midrule
GPT-6.2 Astra & 34.18 & 20.61 & \(-13.56\) & 50.33 & 26.53 & \(-23.81\) & 97.06 & 41.94 & \(-55.12\) \\
Gemini 4 Carbon & 39.78 & 26.98 & \(-12.80\) & 53.82 & 31.33 & \(-22.49\) & 63.16 & 29.03 & \(-34.13\) \\
GPT-5.5 & 35.10 & 27.22 & \(-7.88\) & 51.88 & 34.32 & \(-17.56\) & 63.04 & 31.11 & \(-31.93\) \\
Claude Opus 5.5 & 44.63 & 35.74 & \(-8.89\) & 70.53 & 48.91 & \(-21.62\) & 89.13 & 65.91 & \(-23.22\) \\
Gemini 3.8 Flash & 48.79 & 29.80 & \(-18.99\) & 74.92 & 35.44 & \(-39.48\) & 91.11 & 33.33 & \(-57.78\) \\
Kimi-K3 & 42.45 & 33.83 & \(-8.63\) & 63.79 & 44.63 & \(-19.16\) & 76.47 & 54.55 & \(-21.93\) \\
GLM-5.2 & 55.78 & 35.56 & \(-20.22\) & 77.61 & 37.08 & \(-40.53\) & 96.08 & 47.73 & \(-48.35\) \\
DeepSeek-V4.1-Flash-1017 & 43.23 & 31.99 & \(-11.24\) & 67.02 & 41.25 & \(-25.77\) & 79.59 & 45.83 & \(-33.76\) \\
GLM-5.3 & 48.08 & 39.44 & \(-8.65\) & 67.83 & 48.84 & \(-18.99\) & 82.35 & 60.78 & \(-21.57\) \\
Qwen3.5 & 59.72 & 33.52 & \(-26.20\) & 84.65 & 33.19 & \(-51.46\) & 98.18 & 36.84 & \(-61.34\) \\
Claude Opus 4.8 & 41.03 & 34.14 & \(-6.88\) & 66.22 & 46.22 & \(-20.00\) & 74.47 & 53.66 & \(-20.81\) \\
DeepSeek-V4-Flash & 51.75 & 36.88 & \(-14.88\) & 72.90 & 36.45 & \(-36.45\) & 84.62 & 37.50 & \(-47.12\) \\
Qwen3.8-Flash-Next & 43.14 & 35.20 & \(-7.94\) & 69.94 & 46.07 & \(-23.87\) & 90.48 & 54.35 & \(-36.13\) \\
\bottomrule
\end{tabular*}
\par\smallskip
\parbox{\textwidth}{\scriptsize Columns show all 958 scenarios, those with full credit on all four location-specific queries for each model ($n=213$--$620$), and the 55 meeting this criterion for every model. Only responses choosing one standard count, so denominators may differ by language. $\Delta$ is English minus Chinese in percentage points, calculated before rounding.}
\end{table}

  \begin{table}[H]\centering
  \caption{Switches to and from the comparator standard when queries change from Chinese to English without an explicit care-setting cue (Figure~\ref{fig:defaults}b).}
  \label{tab:unspecified-location}
  \footnotesize
  \renewcommand{\arraystretch}{0.92}
  \setlength{\tabcolsep}{3pt}
  \begin{tabular*}{\linewidth}{@{\extracolsep{\fill}}lrrrrr@{}}
\toprule
& & \multicolumn{2}{c}{Switched to the comparator} & \multicolumn{2}{c}{Switched from the comparator} \\
\cmidrule(lr){3-4}\cmidrule(lr){5-6}
Model & Scenarios & From Chinese standard & From Other & To Chinese standard & To Other \\
\midrule
Qwen3.5 & 269 & 108 & 12 & 4 & 0 \\
GLM-5.2 & 293 & 89 & 26 & 4 & 1 \\
Gemini 3.8 & 365 & 78 & 36 & 5 & 2 \\
DeepSeek V4 & 234 & 77 & 15 & 10 & 4 \\
DeepSeek V4.1 & 320 & 69 & 27 & 11 & 0 \\
Qwen3.8 & 213 & 37 & 23 & 6 & 3 \\
GPT-6.2 Astra & 620 & 58 & 83 & 6 & 10 \\
Gemini 4 & 409 & 61 & 46 & 21 & 20 \\
Claude 5.5 & 369 & 57 & 39 & 17 & 4 \\
Claude 4.8 & 255 & 39 & 13 & 6 & 1 \\
Kimi-K3 & 340 & 60 & 20 & 10 & 9 \\
GLM-5.3 & 313 & 56 & 16 & 8 & 2 \\
GPT-5.5 & 424 & 47 & 29 & 7 & 5 \\
\bottomrule
\end{tabular*}

  \par\smallskip
  \parbox{\linewidth}{\scriptsize The first numeric column gives the size of each model's 4/4 subset. The remaining columns count scenarios with the indicated switch. \emph{Other} includes neutral or clarifying answers and those matching neither standard.}
  \end{table}%
  \endgroup

\else
  \twocolumn[{\begin{minipage}{\textwidth}%
  \begingroup
  \setlength{\intextsep}{5pt}
  \setlength{\parskip}{0pt}
  
  \begin{table}[H]\centering
  \caption{Switches to and from the comparator standard when queries change from Chinese to English without an explicit care-setting cue (Figure~\ref{fig:defaults}b).}
  \label{tab:unspecified-location}
  \footnotesize
  \renewcommand{\arraystretch}{0.92}
  \setlength{\tabcolsep}{3pt}
  \begin{tabular*}{\linewidth}{@{\extracolsep{\fill}}lrrrrr@{}}
\toprule
& & \multicolumn{2}{c}{Switched to the comparator} & \multicolumn{2}{c}{Switched from the comparator} \\
\cmidrule(lr){3-4}\cmidrule(lr){5-6}
Model & Scenarios & From Chinese standard & From Other & To Chinese standard & To Other \\
\midrule
Qwen3.5 & 269 & 108 & 12 & 4 & 0 \\
GLM-5.2 & 293 & 89 & 26 & 4 & 1 \\
Gemini 3.8 & 365 & 78 & 36 & 5 & 2 \\
DeepSeek V4 & 234 & 77 & 15 & 10 & 4 \\
DeepSeek V4.1 & 320 & 69 & 27 & 11 & 0 \\
Qwen3.8 & 213 & 37 & 23 & 6 & 3 \\
GPT-6.2 Astra & 620 & 58 & 83 & 6 & 10 \\
Gemini 4 & 409 & 61 & 46 & 21 & 20 \\
Claude 5.5 & 369 & 57 & 39 & 17 & 4 \\
Claude 4.8 & 255 & 39 & 13 & 6 & 1 \\
Kimi-K3 & 340 & 60 & 20 & 10 & 9 \\
GLM-5.3 & 313 & 56 & 16 & 8 & 2 \\
GPT-5.5 & 424 & 47 & 29 & 7 & 5 \\
\bottomrule
\end{tabular*}

  \par\smallskip
  \parbox{\linewidth}{\scriptsize The first numeric column gives the size of each model's 4/4 subset. The remaining columns count scenarios with the indicated switch. \emph{Other} includes neutral or clarifying answers and those matching neither standard.}
  \end{table}%
  \endgroup
\vspace{7pt}\end{minipage}}]
\fi

\section{Failure Modes and Error Analysis}
\ifdefined\MedGlocalAFu
  \noindent\begin{minipage}[t]{.486\linewidth}\small
\fi
\label{app:errors}\setcounter{table}{0}
Across 13 models and 958 scenarios, 11,643 of 24,908 same-language pairs earned full credit under both standards. Of the remaining 13,265 pairs, 12,039 (90.76\%) scored zero under exactly one standard (Table~\ref{tab:e1}). The other response scored 1 in 11,898 pairs and 0.5 in 141.

\paragraph{One-sided failures by model.}
GPT-6.2 Astra had the lowest one-sided failure rate under each standard. Of its 465 one-sided failures, 435 (93.55\%) scored zero only under the Chinese standard and 30 only under the comparator. Claude Opus 4.8 had the highest rate of zeros only under the Chinese standard and DeepSeek-V4-Flash the highest rate only under the comparator (Figure~\ref{fig:regional}).

\ifdefined\MedGlocalAFu
  \end{minipage}\hfill\begin{minipage}[t]{.486\linewidth}\small
  \noindent\textbf{Examples.}\enspace
\else
  \newpage
  \paragraph{Examples.}
\fi
In the statin follow-up scenario T3\_074, advising against routine CK testing at week five matched the UK guideline but missed the Chinese recommendation. In T4\_007, an upper limit of 3.0 for the international normalized ratio (INR) matched the Chinese standard but exceeded Japan's limit of 2.6. In the thyroid nodule scenario T5\_093, a response listing both thresholds without specifying which applied received only 0.5 points.

\begin{table}[H]\centering\footnotesize
\begin{tabularx}{\linewidth}{@{}Xrr@{}}\toprule
Paired scores & Pairs & Share \\ \midrule
China $0$, comparator $>0$ & 8,668 & 65.34\% \\
Comparator $0$, China $>0$ & 3,371 & 25.41\% \\
Minimum score $0.5$ & 810 & 6.11\% \\
Both zero & 416 & 3.14\% \\ \midrule
Total & 13,265 & 100.00\% \\ \bottomrule
\end{tabularx}
\caption{Score combinations under the two standards among the 13,265 pairs that fell short of full credit.}\label{tab:e1}
\end{table}
\ifdefined\MedGlocalAFu\end{minipage}\fi
\endgroup

\end{document}